\documentclass[10pt,twocolumn,letterpaper]{article}

\usepackage[pagenumbers]{cvpr}

\usepackage{multirow}
\usepackage{makecell}
\usepackage{xspace}
\usepackage{algorithm}
\usepackage{algpseudocode}

\newcommand{\ours}{\textup{\textsc{Wayfarer}}\xspace}
\newcommand{\dfifty}{\ensuremath{\bar{d}}\xspace}
\newcommand\blfootnote[1]{\begingroup\renewcommand\thefootnote{}\footnote{#1}%
  \addtocounter{footnote}{-1}\endgroup}
\usepackage{colortbl}
\definecolor{rankA}{rgb}{.866,.945,.831}
\definecolor{rankB}{rgb}{1,.98,.83}
\definecolor{oursrow}{rgb}{.945,.945,.945}
\newcommand{\best}[1]{\cellcolor{rankA}\textbf{#1}}
\newcommand{\second}[1]{\cellcolor{rankB}\underline{#1}}
\newcommand{\tintkey}[2]{{\setlength{\fboxsep}{1pt}\colorbox{#1}{\strut #2}}}

\AtBeginDocument{\crefname{appendix}{Sec.}{Secs.}\Crefname{appendix}{Section}{Sections}\crefname{subappendix}{Sec.}{Secs.}\Crefname{subappendix}{Section}{Sections}\crefname{subsubappendix}{Sec.}{Secs.}\Crefname{subsubappendix}{Section}{Sections}}

\definecolor{cvprblue}{rgb}{0.21,0.49,0.74}
\usepackage[pagebackref,breaklinks,colorlinks,allcolors=cvprblue]{hyperref}

\title{\ours: Expanding Explorable 3D Worlds\\via Consistency-Driven Image Generation}

\author{Zhaorong Wang$^{*}$\\
University of Tsukuba
\and
Xingchao Yang\\
CyberAgent}

\begin{document}
\twocolumn[{%
\renewcommand\twocolumn[1][]{#1}%
\maketitle
\begin{center}
\centering
\includegraphics[width=\linewidth]{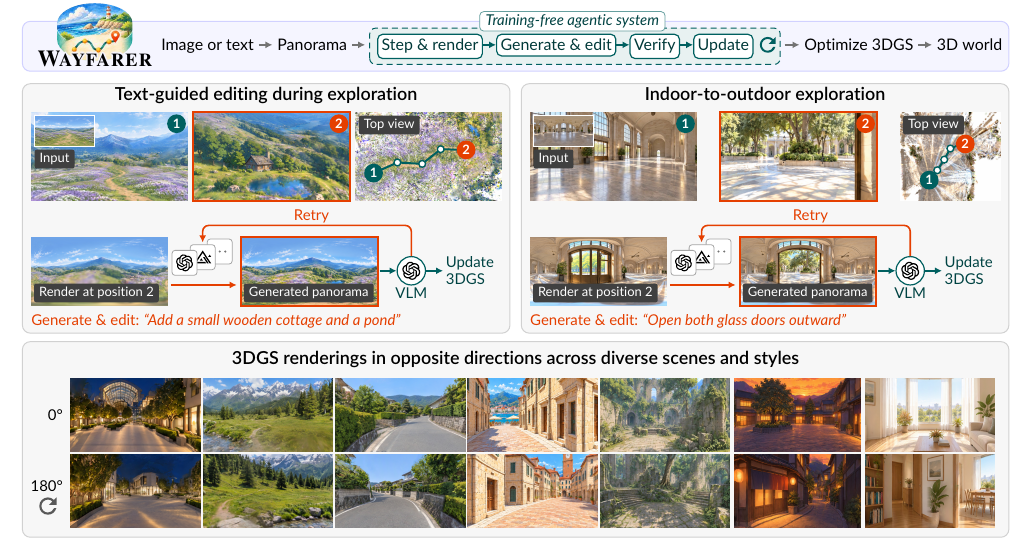}
\captionsetup{hypcap=false}\captionof{figure}{\textbf{\ours grows explorable and editable 3DGS worlds from an image or text prompt.} \emph{Top:} a training-free VLM agent system verifies every generated panorama against the 3D world. \emph{Middle:} dots in the top views mark where generated panoramas update the 3D world. At position 2, the world stays sharp and plausible after a text-guided edit and seamless along the route. \emph{Bottom:} renderings stay sharp looking ahead and back, far from the input, across diverse scenes.}
\label{fig:teaser}
\end{center}

}]
\begin{abstract}
We present \ours,\blfootnote{$^{*}$Work done during an internship at CyberAgent.} a training-free method that builds and expands 3D Gaussian Splatting (3DGS) worlds from an image or text prompt, supporting all-direction viewing and exploration far from the starting position.
Maintaining consistency over such expansion is challenging: video-based methods build 3D worlds from many frames, whose residual inconsistencies accumulate over long routes and blur the reconstruction, while a few wide-coverage panoramas from an image generator reconstruct sharply but can conflict when fused into a shared 3D world.
Our key idea is to use the accumulated 3D world as both a condition for image generation and a reference for consistency verification.
Given this condition, the image generator creates only unseen regions and missing detail, which avoids new inconsistency in observed content.
A vision-language model (VLM) agent system further checks consistency in the generated panoramas and the updated 3D world.
Its feedback guides repair and subsequent expansion, helping preserve previously observed content as the world grows.
Experiments show that \ours produces sharper and more complete worlds than existing methods over long routes.
\ours also supports user interaction, such as editing the world and guiding the direction of exploration.
\end{abstract}

\section{Introduction}
\label{sec:intro}

Generating 3D worlds from an image or text prompt supports applications in virtual reality, games and simulation~\cite{hunyuanworld2025,hyworld2026,yu2025wonderworld}. These applications require worlds that can be viewed in all directions and explored far from the starting position (\cref{fig:teaser}). 
As viewers explore, newly generated content should remain consistent with earlier observations across positions and viewing directions.

\Cref{tab:properties} compares existing world generation methods. Recent video-based methods generate camera-controlled videos and reconstruct 3D worlds from their frames~\cite{ren2025gen3c,bahmani2025lyra,shen2026lyra2}. 
Consistent neighboring frames provide reconstruction constraints, while memory and scene representations help retain observed content~\cite{huang2026worldweave,shen2026lyra2,zhao2025spatia}. However, perspective frames have a limited field of view, so covering all directions requires additional camera motion. As routes lengthen, residual frame inconsistencies can accumulate. Fusing these observations into a shared 3D world can blur structures and textures, even when each frame is sharp.

Panoramas provide wider coverage at each route position, allowing image generators to build sharp 3D worlds from a small number of generated views~\cite{wimbauer2026stepper,schnepf2026sphericaldreamer}. This makes them a promising basis for all-direction viewing and long-range exploration. However, consistency between neighboring panoramas does not ensure compatibility with the accumulated world. 
Recent work uses vision-language models (VLMs) to verify generated views in both image and 3D reconstruction space~\cite{erkoc2026worldagents}. Yet such a method is limited in long-range exploration. (1) The verification operates on a fixed number of views, which confines the world to a limited region that cannot keep expanding. (2) Inconsistent views are discarded and regenerated as a whole, which requires costly repeated resampling and also redraws clearly observed content. (3) In addition, as the route grows, new content can conflict with earlier observations even when each view passes verification. Such conflicts appear as duplicated surfaces or as geometry that blocks previously \mbox{visible}~scenery.

To address these challenges, we introduce \ours, a training-free system that (1) keeps expanding a 3D world step by step, with each step going as far as the consistency checks allow, (2) updates content selectively, according to how well each region has already been observed, and (3) checks each new panorama and then the updated world against earlier observations. To keep generation consistent with the accumulated world rather than a single earlier image, we condition an off-the-shelf image generator on a rendering of the world at each new position. A generator that redraws the whole image may nevertheless alter clearly observed regions. We therefore use geometric cues and VLM judgments to identify these regions and preserve their content. The generator then only fills unseen regions and adds detail to regions seen from afar, with their rendering as the condition.
To verify that the new content agrees with the existing world, we use a VLM agent system for a panorama-level check that compares the new panorama with earlier observations. To further find inconsistencies that appear only in 3D, we add a world-level check after 3D optimization. To prevent inconsistency from accumulating along the route, we retain only expansions that pass both checks. When a check fails, we repair only the affected regions and repeat the repair-and-check loop to resolve the remaining inconsistencies. When the checks still fail after this loop, we shorten the step to maintain quality.
Experiments on various scenes show that \ours matches the strongest video-based method in image quality near the start. Along long routes, \ours stays close to the same quality, whereas video-based worlds degrade with distance. The same system supports text-guided editing and routes directed by target objects or coarse proxy geometry. \Cref{fig:teaser} shows exploration and editing across diverse scenes.

\begin{table}[t]
\centering
\caption{\textbf{Properties of world generation methods.} \ours is training-free, covers all directions with panoramas and places each panorama according to consistency checks.}
\label{tab:properties}
\footnotesize
\setlength{\tabcolsep}{2pt}
\resizebox{\linewidth}{!}{%
\begin{tabular}{@{}lcll@{}}
\toprule
Method & Training-free & Generated views & View placement \\
\midrule
Lyra 2 & $\times$ & Perspective video & Given camera path \\
HY-World 2.0 & $\times$ & Panorama + video & Preset trajectories \\
WonderWorld & \checkmark & Perspective & User-chosen views \\
SphericalDreamer & \checkmark & Panoramas & Evenly spaced \\
WorldMesh & \checkmark & Perspective & Preset by floor plan \\
WorldAgents & \checkmark & Perspective & Fixed view budget \\
\midrule
\textbf{\ours} & \checkmark & Panoramas & Adaptive, check-driven \\
\bottomrule
\end{tabular}}
\end{table}

Our contributions are as follows:
\begin{itemize}[leftmargin=*,itemsep=1pt,topsep=2pt]
\item A training-free VLM agent system for expanding 3DGS worlds with $360^\circ$ coverage that can be explored along long routes.
\item A consistency-driven expansion scheme that keeps, refines or creates content according to observation distance, and verifies each new panorama and the updated 3DGS world against earlier observations, with local repair, free-space pruning and a check-driven step policy.
\item Comparisons on indoor and outdoor scenes showing quality on par with video-based methods near the start and higher quality and coverage along long routes, with applications to world editing and target- or proxy-guided~\mbox{exploration}.
\end{itemize}

\section{Related Work}
\label{sec:related}
\begin{figure*}[t]
\centering
\includegraphics[width=\linewidth]{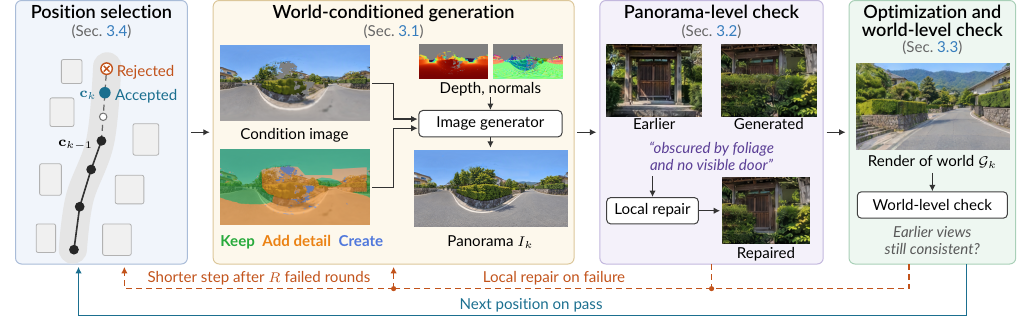}
\caption{\textbf{Overview of \ours.} \ours expands a 3DGS world from an image or text prompt panorama by panorama. At each position $\mathbf{c}_k$, we render the world $\mathcal{G}_{k-1}$ as the condition image and divide it by the magnification $m(x)$ into parts to keep, to add detail to and to create. A VLM checks the panorama and the optimized world. On failure, we repair the panorama locally or take a shorter step.}
\label{fig:pipeline}
\end{figure*}

\paragraph{Video-based 3D world generation.}
Camera-controlled video and multi-view diffusion models generate views along a given trajectory~\cite{wang2024motionctrl,he2024cameractrl,kong2024dreamdrone,gao2024cat3d,wu2024reconfusion,zhou2025seva,ball2025genie}, and 3D scenes are then reconstructed from the generated views~\cite{liu2024reconx,sun2024dimensionx,liang2024wonderland,chen2024flexworld,szymanowicz2025bolt3d,li2026flashworld,zhang2025worldprompter,bahmani2025lyra,hoellein2026world}.
To keep long videos consistent, recent methods add memory to the video model, either by retrieving past frames~\cite{yu2025context,xiao2025worldmem,li2025vmem,zhang2025framepack} or by rendering an accumulated 3D representation or a proxy scene as the condition~\cite{ren2025gen3c,zhao2025spatia,huang2026worldweave,zhu2026demiurge,chen2026codeworld}.
Lyra~2~\cite{shen2026lyra2} combines such memory with feed-forward reconstruction for long walkthroughs, and HY-World~2.0~\cite{hyworld2026} expands a generated panorama with videos and reconstructs the result with WorldMirror~\cite{liu2026worldmirror}.
However, small inconsistencies among dense frames blur the reconstruction and accumulate as the route lengthens.
\ours instead builds the 3DGS world from a few panoramas that cover all directions and avoid such accumulation, each followed by a consistency check to keep the reconstruction sharp along long routes.

\paragraph{Image-based scene generation.}
Perspective-based methods repeatedly project the scene to a new view, complete the view and lift the result to 3D~\cite{liu2021infinite,li2022infinitezero,fridman2023scenescape,hollein2023text2room,chung2023luciddreamer,shriram2025realmdreamer,yu2024wonderjourney,yu2025wonderworld,cao2026wonderzoom}, or generate the views with novel-view and multi-view diffusion models~\cite{liu2023zero123,liu2023syncdreamer,sargent2024zeronvs,tang2024mvdiffusion,schneider2025worldexplorer}.
To cover all directions, panoramas from panorama generators~\cite{chen2022text2light,wang2024stitch,zhang2024panfusion} are lifted to 3D scenes~\cite{zhou2024dreamscene360,yang2024layerpano3d,hunyuanworld2025,wang2026worldgen,wang2026one2scene}, and recent methods extend the explorable range with panoramas at several positions~\cite{wimbauer2026stepper,schnepf2026sphericaldreamer,li2026pano2world,wakeham2026perspective360}.
Another group obtains consistency from a 3D layout that is given by the user or generated in advance~\cite{schult2024controlroom3d,SpatialGen,schneider2026worldmesh}.
However, each new image is conditioned only on nearby generations or a coarse layout, so inconsistencies accumulate across the scene.
\ours conditions an off-the-shelf image generator on a render of the whole 3DGS world, and each panorama therefore follows everything generated so far without requiring a trained multi-view model or a prepared layout.

\paragraph{Verification, repair and view selection.}
Language models can review a generated result and correct it over several rounds~\cite{madaan2023selfrefine,wang2024genartist,jaiswal2026iterative}, and large language model (LLM) agents have been used to write 3D scene programs~\cite{hu2024scenecraft}.
WorldAgents~\cite{erkoc2026worldagents} conditions image generation on intermediate 3D reconstructions and verifies candidates in both image and reconstruction space. The verification operates on a fixed number of views, which limits the covered region. Rejected views are resampled as a whole, which is costly and can introduce new inconsistencies.
In contrast, \ours repairs only the inconsistent regions and checks consistency at the panorama and world levels as the world keeps expanding.
Diffusion-based fixers remove artifacts from rendered views~\cite{wu2025difix3d,liu2024enhancer,vuong2026fixanything,delutio2026artifixer} and are complementary to our checks.
For view selection, active reconstruction selects views that are informative or improve coverage~\cite{jiang2023fisherrf,chen2024gennbv,li2024activesplat,jin2024activegs,li2025nextbestpath,chen2026coverage,liu2026cmevs,yu2024viewcrafter}, while scene generation mostly follows preset trajectories~\cite{hollein2023text2room,chung2023luciddreamer,schneider2025worldexplorer}.
A preset step ignores how far consistent content can be generated, whereas \ours sets each step from the consistency checks, which helps the world expand with few generations while staying consistent (\cref{tab:properties}).

\section{Method}
\label{sec:method}
\begin{figure*}[t]
\centering
\includegraphics[width=\linewidth]{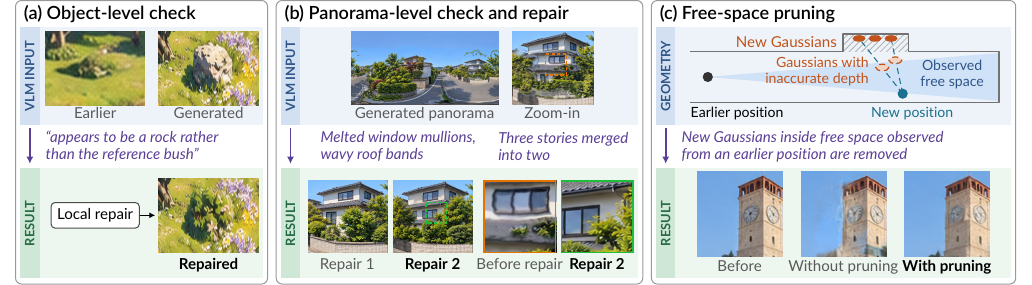}
\caption{\textbf{Checks at the object, panorama and world levels.} (a) An object that differs from the earlier panorama is repaired locally. (b) Panorama-level feedback drives two rounds of repair. (c) New Gaussians in free space observed earlier are pruned.}
\label{fig:iterrepair}
\end{figure*}
\ours takes an image or a text prompt and returns a 3D Gaussian Splatting (3DGS) world~\cite{kerbl2023gaussian} built from panoramas generated at a sequence of positions (\cref{fig:pipeline}).
The image generator outpaints the input image into an equirectangular panorama $I_0$ or generates $I_0$ from the text prompt. We estimate the depth and normals of $I_0$ with PaGeR~\cite{bozic2026pager} and optimize an initial 3DGS world $\mathcal{G}_0$.
Step $k$ selects a new position $\mathbf{c}_k$ (\cref{sec:method:expand}), generates the panorama $I_k$ conditioned on a render of $\mathcal{G}_{k-1}$ (\cref{sec:method:scale}), applies the panorama-level check to $I_k$ (\cref{sec:method:vlm}), optimizes the panoramas into the 3DGS world $\mathcal{G}_k$ and applies the world-level check to $\mathcal{G}_k$ (\cref{sec:method:world}).
Distances are measured in units of \dfifty, the median non-sky depth at the current position.

\subsection{World-conditioned generation}
\label{sec:method:scale}

\paragraph{Condition image.}
To inform the image generator of what already exists around $\mathbf{c}_k$, we render $\mathcal{G}_{k-1}$ at $\mathbf{c}_k$. We observe that a 3DGS render at a new position is often blurry, whereas pixels of earlier panoramas reprojected through their depth retain sharp detail and provide a stronger condition. We therefore replace the rendered color by the reprojected pixels wherever an earlier panorama observes the surface. The resulting condition image covers everything generated so far rather than only the previous panorama. We additionally provide depth and normal images rendered from $\mathcal{G}_{k-1}$ to indicate the geometry of the observed surfaces.
Since every regenerated region may introduce new inconsistency, the generator should draw only what the condition image lacks. We therefore divide the condition image into three parts by how much detail it already contains.

For a surface point $\mathbf{X}$ seen from a new position $\mathbf{c}$, we define the magnification as
\begin{equation}
  m(\mathbf{X};\mathbf{c}) \;=\; \frac{\min_{j<k}\,\lVert \mathbf{X}-\mathbf{c}_j\rVert}{\lVert \mathbf{X}-\mathbf{c}\rVert},
  \label{eq:mag}
\end{equation}
where the minimum is taken over the earlier positions $j$ that observe $\mathbf{X}$.
For $m\le 1$, an earlier panorama has observed the surface from at least as close as the new position, so the condition image already contains enough detail.
As $m$ grows, the condition image contains less of the fine texture, whereas layout and low-frequency color remain reliable.
Two thresholds $m_{\mathrm{keep}}<m_{\mathrm{hi}}$ on $m(x)$ separate the three parts, and we set $m_{\mathrm{keep}}=0.8$ and $m_{\mathrm{hi}}=2$.

\paragraph{Observed region.}
For pixels with valid depth and $m(x)\le m_{\mathrm{keep}}$, regenerating would add no detail and could only introduce inconsistency, so the generator keeps them.
Since the generator output may deviate from the condition image even in the observed region, we paste the kept pixels back after generation, so that kept content matches earlier panoramas exactly. However, the generator may also place a new object in front of kept content, and pasting back everywhere would overwrite part of this object. To avoid cutting such near objects, we paste back only where the depth of the generator output $\hat{I}_k$ agrees with the rendered depth,
\begin{equation}
  I_k = W\odot S + (1-W)\odot \hat{I}_k ,
  \label{eq:paste}
\end{equation}
where $S$ contains the kept pixels of the condition image and $W\in[0,1]$ is a per-pixel feathered weight that is zero outside the observed region and where the two depths disagree.

\paragraph{Magnified region.}
Surfaces with $m_{\mathrm{keep}}<m(x)\le m_{\mathrm{hi}}$ have a known layout, but their texture becomes stretched and speckled as $m$ grows, and image generators tend to interpret such texture as surface material (\eg, asphalt becomes cobblestones). The generator adds detail to these pixels.
We therefore blur the condition image with a Gaussian whose width grows with $m(x)$. The prompt further instructs the generator to take only color and layout from blurred regions.
To indicate the original material of the blurred regions, we additionally provide crops of these regions from the original panoramas as reference images.

\paragraph{Unobserved region.}
Where no earlier panorama has observed the surface, or where $m(x)>m_{\mathrm{hi}}$ and the existing texture is too coarse to follow, the generator creates new content that continues the surrounding layout.

\subsection{Panorama-level check}
\label{sec:method:vlm}

An image generator may not fully adhere to the condition image, so the regions outside the kept pixels may still contradict earlier panoramas. We therefore use the VLM to verify the consistency of each panorama with earlier panoramas, for individual objects and for the panorama as a whole.

\begin{figure*}[t]
\centering
\includegraphics[width=\linewidth]{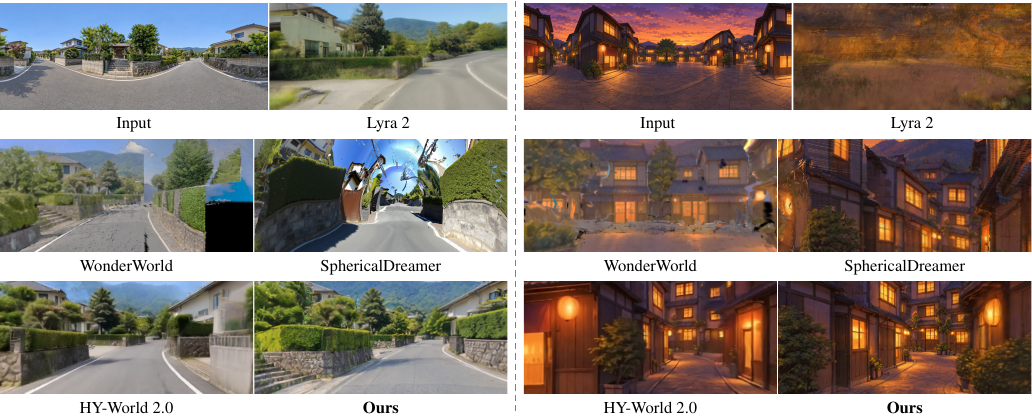}
\caption{\textbf{Qualitative comparison.} We show each method at the view it covers best in two street scenes at a $65^\circ$ field of view. \ours is sharper than HY-World~2.0 and Lyra~2. In the left scene, WonderWorld leaves holes and SphericalDreamer bends the geometry.}
\label{fig:compare}
\end{figure*}

\paragraph{Object-level check.}
Since VLMs perceive local details more reliably when a question refers to a specific region~\cite{wu2024vstar,zhang2025mllms}, we ask the VLM whether each individual object is consistent with earlier panoramas, instead of asking about the whole panorama at once. We segment the earlier panoramas into object instances with SAM~3~\cite{carion2025sam3,kirillov2023sam,ravi2024sam2} and project each instance mask to the new position. We check each object twice, in the condition image before generation and in the new panorama after generation.
The first check prevents an object from being kept only in part. Since the kept pixels are pasted back unchanged and all other pixels are redrawn, an object that crosses the boundary between the two is pasted back and redrawn in part, which leaves a broken or duplicated object. We therefore show the VLM the render of each object in the condition image next to the crop of the object from its original panorama and ask whether to keep or regenerate the object as a whole (see the appendix).
The second check prevents inconsistent objects from entering the 3DGS world, where an object that is missing, displaced or altered relative to earlier panoramas would appear as ghosting. We therefore show the VLM the crop of each object from its original panorama again, now next to the region of the object in the new panorama, and ask whether the object is consistent (\cref{fig:iterrepair}a).

\paragraph{Whole-panorama check.}
To also detect inconsistency broader than a single object, such as a change in room layout or relative scale, we additionally ask the VLM whether the layout of the whole panorama matches the condition image, and reject the panorama otherwise.

\paragraph{Iterative repair.}
When a check finds inconsistent objects, we repair the panorama and repeat the checks (\cref{fig:iterrepair}b), which reduces missed inconsistency and also covers defects that a repair may reintroduce. Each repair regenerates only the inconsistent objects with a local edit, so that consistent regions remain unchanged. The defects that remain are written into the next edit prompt (e.g., ``the window frame is duplicated''), similar to iterative refinement with self-feedback in language models~\cite{madaan2023selfrefine}.

\subsection{Optimization and world-level check}
\label{sec:method:world}

\paragraph{Optimization.}
When optimizing a 3DGS world from panoramas, the perspective views cut from one panorama share one position and provide no parallax. To obtain reliable 3D geometry, we additionally supervise the 3DGS optimization with estimated depth and normals.
To fuse the new panorama into the 3DGS world at a consistent scale, we estimate its depth with WorldMirror~\cite{liu2026worldmirror} and align the depth to the rendered depth of the existing 3DGS world. We then initialize new Gaussians from the aligned depth in the magnified and unobserved regions, since the observed region is already represented in the 3DGS world.
To reduce artifacts in views between positions, we repair frames rendered along the route with the off-the-shelf ArtiFixer~\cite{delutio2026artifixer} and add the repaired frames as pseudo-views with an LPIPS loss~\cite{zhang2018unreasonable}.

\paragraph{Free-space consistency.}
After a new panorama is optimized into the 3DGS world, some new Gaussians appear as floating artifacts that block scenery visible from earlier positions. Such Gaussians are initialized from estimated depth that contains local errors, which the alignment cannot correct, because the regions outside the observed region have no depth in the existing 3DGS world to align to. Although earlier panoramas did not observe these regions, a surface visible from an earlier position implies that the space between the position and the surface is empty, and new Gaussians should not enter this space.
To remove such Gaussians, we freeze the radial depth $d_j$ rendered from the 3DGS world at each earlier position $\mathbf{c}_j$ before adding a panorama.
We delete a new Gaussian if, seen from any earlier position $\mathbf{c}_j$, it lies closer than $\rho\,d_j$ along its viewing ray, with $\rho=0.9$, both at initialization and after densification.
Following the exclusion principle of space carving~\cite{kutulakos2000theory}, pruning protects observed free space (\cref{fig:iterrepair}c).

\paragraph{World-level check.}
Some inconsistency still remains in the panoramas and becomes visible only in the optimized 3DGS world. After optimization, we therefore verify that the 3DGS world seen from earlier positions is preserved. We check that (i) the far-field appearance at every earlier position is preserved (masked PSNR drop of at most $\tau=1$\,dB relative to the previous 3DGS world), and (ii) frames sampled along the route pass VLM review. When a check fails, we repair the failed regions of the panorama and repeat the optimization and the check for up to $R=2$ rounds. We keep only the results that pass both checks, which reduces the accumulation of inconsistency along the route.

\subsection{Greedy step policy}
\label{sec:method:expand}

Consistent generation becomes more difficult as the new position moves farther from the 3DGS world. To extend the route as far as possible, we select the positions of new panoramas greedily, trying the farthest candidate first and moving closer only when repairs fail.
Along a moving direction $\mathbf{d}$ chosen by the user, a target object or the VLM, the candidate step lengths are $\mathcal{S}=\{\lambda_1,\lambda_2,\lambda_3\}\,\dfifty$ with $(\lambda_1,\lambda_2,\lambda_3)=(1.5,1.0,0.5)$. Since \dfifty is recomputed at the current position, the same candidates apply to different types of scenes, such as narrow interiors and open streets.
The policy takes the largest step that passes the checks, $s^*=\max\{s\in\mathcal{S}:V(B(s))=1\}$, where $B(s)$ denotes the panorama and 3DGS world generated at step length $s$ after at most $R$ repair rounds, and $V(\cdot)\in\{0,1\}$ indicates whether the result passes the world-level check (full algorithm in the appendix).
The expansion stops after a number of steps specified by the user, and the user can also specify the panorama positions directly.
The policy follows the same strategy as backtracking line search in numerical optimization~\cite{nocedal2006numerical}, which starts from a large step and shrinks the step until an acceptance condition holds.

\section{Experiments}
\label{sec:exp}
\begin{figure*}[t]
\centering
\includegraphics[width=\linewidth]{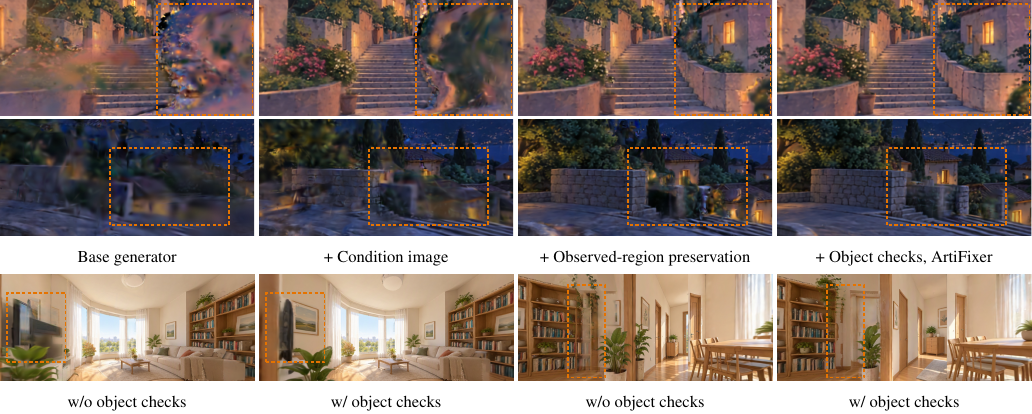}
\caption{\textbf{Stage ablation at matched poses.} \emph{Top two rows:} two scenes under the configurations of \cref{tab:ablation}, where each added stage restores the layout or sharpens observed structure. \emph{Bottom row:} object checks prevent duplicated copies of the television and the bookshelf.}
\label{fig:ablationpairs}
\end{figure*}
\subsection{Setup}
\label{sec:exp:setup}
We compare \ours qualitatively and quantitatively with the state-of-the-art video-based methods HY-World~2.0~\cite{hyworld2026} and Lyra~2~\cite{shen2026lyra2}, as well as the image-based methods WonderWorld~\cite{yu2025wonderworld} and SphericalDreamer~\cite{schnepf2026sphericaldreamer}. Since our results use the off-the-shelf ArtiFixer~\cite{delutio2026artifixer} repair, we also applied the same repair to HY-World~2.0, which has the closest quality to \ours. We evaluate WonderWorld and SphericalDreamer on outdoor scenes, since both methods are designed and evaluated for those scenes only~\cite{yu2025wonderworld,schnepf2026sphericaldreamer}. We also compare with WorldMesh~\cite{schneider2026worldmesh}, which requires a floor plan as additional input, in the appendix.
We additionally compare with WorldAgents~\cite{erkoc2026worldagents}\footnote{No official implementation was publicly available at the time of our experiments, so we reimplemented WorldAgents following the paper.}, with implementation details and results in the appendix.
We evaluate all methods on views rendered from their 3D worlds rather than on generated videos, and report Q-Align~\cite{wu2024qalign} and CLIP-IQA+~\cite{wang2023clipiqa} for image quality. To measure how well the input is preserved, we also report start PSNR~\cite{wang2009mse} and start LPIPS~\cite{zhang2018unreasonable}, between the input image and the view rendered at the input camera. To measure the completeness of a world, we additionally report coverage, the fraction of each rendered view that is covered by Gaussians, measured as the pixels with opacity of at least 0.5.

\begin{table}[t]
\centering
\caption{\textbf{Two-panorama comparison.} The top block covers all scenes and the bottom block the outdoor scenes WonderWorld and SphericalDreamer support. \tintkey{rankA}{\textbf{Best}} and \tintkey{rankB}{\underline{second best}} per column.}
\label{tab:main}
\footnotesize
\setlength{\tabcolsep}{3pt}
\begin{tabular}{@{}lcccc@{}}
\toprule
& \multicolumn{2}{c}{Start view} & & \\
\cmidrule(lr){2-3}
Method & PSNR$\uparrow$ & LPIPS$\downarrow$ & Q-Align$\uparrow$ & CLIP-IQA+$\uparrow$ \\
\midrule
HY-World 2.0 & \best{30.61} & 0.120 & 2.959 & 0.478 \\
HY-World 2.0 + ArtiFixer & 29.91 & 0.132 & \second{3.003} & \second{0.487} \\
Lyra~2 & 6.95 & 0.690 & 2.186 & 0.467 \\
\midrule
\textbf{\ours} w/o ArtiFixer & \second{30.05} & \best{0.101} & 2.900 & 0.479 \\
\textbf{\ours} & 29.87 & \second{0.110} & \best{3.004} & \best{0.505} \\
\midrule
\multicolumn{5}{@{}l}{\emph{Outdoor subset}} \\
HY-World 2.0 & \best{29.98} & \second{0.125} & 2.891 & 0.484 \\
HY-World 2.0 + ArtiFixer & \second{29.20} & 0.140 & \second{2.910} & 0.493 \\
Lyra~2 & 6.90 & 0.694 & 2.118 & 0.457 \\
WonderWorld & 7.00 & 0.647 & 1.958 & 0.445 \\
SphericalDreamer & 12.55 & 0.654 & \best{3.200} & \second{0.503} \\
\textbf{\ours} & 28.75 & \best{0.119} & 2.889 & \best{0.510} \\
\bottomrule
\end{tabular}
\end{table}

\begin{table}[t]
\centering
\caption{\textbf{Ablation study.} PSNR measures how well the input panorama is preserved. CLIP-IQA+ measures image quality, averaged over all views for ``avg'', the views midway between the two panoramas for ``mid'', and the 10\% of views with the lowest scores for ``tail10''. \tintkey{rankA}{\textbf{Best}} and \tintkey{rankB}{\underline{second best}} per column.}
\label{tab:ablation}
\footnotesize
\setlength{\tabcolsep}{3.5pt}
\begin{tabular}{@{}lcccc@{}}
\toprule
 & & \multicolumn{3}{c}{CLIP-IQA+$\uparrow$} \\
\cmidrule(l){3-5}
Stage added & PSNR$\uparrow$ & avg & mid & tail10 \\
\midrule
Base generator & 27.37 & 0.389 & 0.363 & 0.272 \\
+ Condition image & 31.87 & 0.486 & 0.471 & 0.391 \\
+ Observed-region preservation & \best{33.27} & \second{0.498} & \second{0.484} & \second{0.398} \\
+ Object checks & \second{33.09} & 0.496 & 0.482 & 0.391 \\
+ ArtiFixer & 32.73 & \best{0.515} & \best{0.510} & \best{0.422} \\
\bottomrule
\end{tabular}
\end{table}

\subsection{Comparison with world generation methods}
\label{sec:exp:compare}
\label{sec:exp:long}
\paragraph{Two-panorama comparison.}
\label{sec:exp:main}
To compare the methods on diverse scenes, we first expanded each of 24 text-generated input panoramas by one step into a two-panorama world. We rendered all worlds at the same camera poses, sampled along the route between the two panoramas and at positions offset to the left and right of the route. In this two-panorama comparison (\cref{tab:main}, with qualitative results in the appendix), \ours achieves the highest CLIP-IQA+ and the best start LPIPS, both on all 24 scenes and on the twelve outdoor scenes that WonderWorld and SphericalDreamer also support. These results show that building the world from the panoramas of an image generator yields sharp views, while preserving the observed region keeps the world faithful to the input panorama. HY-World~2.0 with ArtiFixer repair comes closest and matches \ours in Q-Align, since the frame inconsistencies of its generated videos have not yet accumulated at this short distance. Lyra~2 and WonderWorld score lowest because both methods generate perspective views toward the route and leave most of the evaluated views empty. On the outdoor scenes, SphericalDreamer reaches the highest Q-Align, since its point-cloud worlds keep the sharp pixels of the generated images, but these worlds bend away from the input geometry (\cref{fig:compare}), as reflected by its start PSNR of 12.55\,dB.

\paragraph{Long-route comparison.}
To compare the methods far from the starting position, we also expanded five illustrated and photographic inputs along long routes. For a fair comparison, each method follows a camera path suited to its own world, since a single shared route would disadvantage the baselines (the appendix shows results on a route aligned to ours). We therefore compare the worlds at the same distance from the start, where we render views sampled in all directions. To compare scenes of different scale, we measure the distance in units of the median non-sky depth $\bar d_0$ of the input panorama. In \cref{tab:longrange}, \ours keeps both quality scores beyond $3\bar d_0$ close to the scores near the start, whereas the scores of HY-World~2.0 decrease, since its world is expanded with generated videos whose residual frame inconsistencies accumulate along the route. With ArtiFixer repair, HY-World~2.0 is on par with \ours near the start but still falls behind far from the start, which indicates that existing generative repair cannot remove the accumulated inconsistencies. Even along their own paths, Lyra~2 and WonderWorld score lower at every distance and reach only 91.6\% and 65.3\% coverage, since perspective views with a limited field of view leave the other directions blurred or empty.
\begin{table}[t]
\centering
\caption{\textbf{Comparison at matched distance from the start.} We pair each method with \ours over the same distance range (four outdoor scenes for WonderWorld), so \ours's scores differ between pairs. Near is within $3\bar d_0$ of the start and far is from $3$ to $10\bar d_0$. \tintkey{rankA}{\textbf{Bold}}: better of each pair.}
\label{tab:longrange}
\footnotesize
\setlength{\tabcolsep}{3.5pt}
\begin{tabular}{@{}lccccc@{}}
\toprule
& \multicolumn{2}{c}{CLIP-IQA+$\uparrow$} & \multicolumn{2}{c}{Q-Align$\uparrow$} & \multirow{2}{*}{\makecell{Cover.\\(\%)$\uparrow$}} \\
\cmidrule(lr){2-3}\cmidrule(lr){4-5}
Method & Near & Far & Near & Far & \\
\midrule
HY-World~2.0 & 0.465 & 0.342 & 2.74 & 2.19 & 98.0 \\
\cellcolor{oursrow}\quad\textbf{\ours} & \best{0.490} & \best{0.452} & \best{2.85} & \best{2.74} & \best{99.7} \\
\addlinespace[3pt]
HY-World~2.0 + ArtiFixer & \best{0.498} & 0.416 & \best{2.93} & 2.49 & \best{99.8} \\
\cellcolor{oursrow}\quad\textbf{\ours} & 0.490 & \best{0.452} & 2.85 & \best{2.74} & 99.7 \\
\addlinespace[3pt]
Lyra~2 & 0.336 & 0.364 & 2.05 & 2.05 & 91.6 \\
\cellcolor{oursrow}\quad\textbf{\ours} & \best{0.490} & \best{0.452} & \best{2.85} & \best{2.77} & \best{99.8} \\
\addlinespace[3pt]
WonderWorld & 0.345 & 0.273 & 2.21 & 2.18 & 65.3 \\
\cellcolor{oursrow}\quad\textbf{\ours} & \best{0.491} & \best{0.466} & \best{2.80} & \best{2.75} & \best{99.7} \\
\bottomrule
\end{tabular}
\end{table}

We additionally compare with our WorldAgents reimplementation in the appendix, where \ours achieves higher CLIP-IQA+ and coverage and is preferred in 98.2\% of user-study responses.
This is because, under its published fixed-view budget, WorldAgents covers a limited region around the input. \ours expands the world, refining previously distant surfaces while preserving reliable observations.

\paragraph{User study.}
We conducted a blinded user study with 27 participants, who compared \ours with HY-World~2.0, Lyra~2 and WonderWorld on seven scenes. Participants compared walkthrough videos and screenshots of \ours and one of these methods side by side in randomized positions, with details in the appendix. Every participant preferred \ours over every other method (\cref{tab:userstudy}). HY-World~2.0 came closest because its worlds are nearly as complete as those of \ours (98.0\% coverage in \cref{tab:longrange}), but fell behind in sharpness, where participants preferred \ours in 97.7\% of answers.

\subsection{Ablation study}
\label{sec:exp:ablation}
We ablate \ours by adding its stages one at a time on eight two-panorama worlds (\cref{tab:ablation,fig:ablationpairs}). For each stage, we report input-panorama PSNR{} to measure how well the input is preserved and CLIP-IQA+ to measure the quality along the route. Given only the input panorama and a text description of the camera motion, the base generator produces a panorama that conflicts with the input panorama, which shows that consistent expansion requires a rendering of the 3DGS world as condition. Adding the condition image shows the generator what already exists around the new position and restores the scene layout, which raises input-panorama PSNR{} from 27.37 to 31.87\,dB. Preserving the observed region then keeps the observed content identical to the input panorama, so that structures such as stone walls and steps stay sharp (\cref{fig:ablationpairs}) and the PSNR rises to 33.27\,dB. This gain holds in every scene and also with a different image generator~\cite{bfl2025flux2} (see the appendix). Both stages also raise CLIP-IQA+ along the route, which confirms that panoramas consistent with the 3DGS world yield sharper views between the two positions. The object-check stage, which also blurs magnified regions, affects only a small part of each panorama, so the averages over scenes remain nearly unchanged, while the object checks improve the consistency of individual objects and thus the visual quality (bottom row of \cref{fig:ablationpairs}). Finally, the generative repair of ArtiFixer introduces slight inconsistency with the input panorama, as reflected by a small decrease in PSNR, but improves all CLIP-IQA+ scores along the route.

To evaluate free-space pruning, we also extended four scenes by one or two panoramas with and without pruning. Since pruning removes the new Gaussians that would block the scenery seen from earlier positions, we compared the far field rendered at every earlier position before and after the 3D optimization (full table in the appendix). Without pruning, the far-field PSNR drops by up to 1.66\,dB, while pruning decreases the largest drop to 0.88\,dB.

\paragraph{Check-driven step policy.}
\label{sec:exp:tradeoff}
We additionally replace the step policy, which takes the longest step that passes the checks, with a fixed long step or a fixed short step (full table in the appendix). The fixed long step lowers the quality of the worst views from 0.33 to 0.22 in CLIP-IQA+ for an indoor scene, since a longer step makes consistency with the 3DGS world more challenging, while the fixed short step requires more panoramas to cover the same distance.

\subsection{Applications}
\label{sec:exp:apps}
\ours also supports user control within the same expansion steps, where users can edit a panorama and thus the world with a text or image prompt, control the heading of later steps with a target object, and control the global layout with coarse proxy geometry (examples in the appendix).
\begin{table}[t]
\centering
\caption{\textbf{User study.} Share of answers (\%) that prefer \ours over each method for each rated aspect. In almost all other answers, participants rated the two methods as similar.}
\label{tab:userstudy}
\footnotesize
\setlength{\tabcolsep}{3.5pt}
\begin{tabular}{@{}lccccc@{}}
\toprule
Method & Sharpness & Stability & Fidelity & Completeness & Overall \\
\midrule
HY-World~2.0 & 97.7 & 82.4 & 75.5 & 82.4 & 85.2 \\
Lyra~2 & 99.5 & 91.7 & 93.5 & 100 & 96.3 \\
WonderWorld & 98.6 & 91.7 & 98.1 & 97.2 & 97.1 \\
\bottomrule
\end{tabular}
\end{table}

\section{Conclusion}
\label{sec:conclusion}\label{sec:discussion}
We presented \ours, a training-free VLM agent system that builds 3DGS worlds from an image or a text prompt and expands their coverage in viewing angle and distance. The key idea is to expand the world step by step, adding only what the accumulated 3D world lacks and correcting what conflicts with the accumulated 3D world. To this end, we condition the image generator on a render of the whole 3DGS world. We then check each result at the panorama level and the world level, and we repair only the inconsistent regions or take a shorter step. Quantitative comparisons and a user study show that \ours stays on par with video-based methods in image quality at short range and surpasses them over long routes. Two limitations remain. First, high quality between positions may require shorter steps and thus more generation calls. Second, in scenes with complex lighting, the generator may ignore how lighting changes with position, so shadows from different positions can disagree in the 3DGS world. Future work can extend the consistency checks to lighting. Being training-free, \ours also improves as image generators and VLMs advance. To conclude, \ours shows that image generation with explicit consistency checks in 3D offers a practical route to large, high-quality explorable worlds.

\clearpage
\makeatletter
\newpage
\twocolumn[{%
\centering
{\Large\textbf{Appendix}\par}\vspace{1.0em}
\footnotesize
\captionsetup{hypcap=false}\captionof{table}{\textbf{Guide to the appendix.} Each row quotes a sentence of the main paper that refers to the appendix and gives its section.}\label{tab:app:guide}
\vspace{2pt}
\begin{tabular}{@{}lp{0.58\linewidth}p{0.32\linewidth}@{}}
\toprule
 & Sentence in the main paper & In this appendix \\
\midrule
Sec.~3.2 & ``\ldots ask whether to keep or regenerate the object as a whole (see the appendix).'' & Object-level check, \cref{sec:app:gen} \\
Sec.~3.4 & ``\ldots passes the world-level check (full algorithm in the appendix).'' & Full algorithm, \cref{sec:app:stepalg} \\
Sec.~4.1 & ``We also compare with WorldMesh \ldots in the appendix.'' & Comparison with WorldMesh, \cref{sec:app:worldmesh} \\
Sec.~4.1 & ``We additionally compare with WorldAgents \ldots in the appendix.'' & Comparison with WorldAgents, \cref{sec:app:worldagents} \\
Sec.~4.2 & ``\ldots (\cref{tab:main}, with qualitative results in the appendix) \ldots'' & Qualitative results, \cref{fig:qual} \\
Sec.~4.2 & ``\ldots (the appendix shows results on a route aligned to ours).'' & Comparison at the same positions, \cref{sec:app:alignedviews} \\
Sec.~4.2 & ``\ldots compare with our WorldAgents reimplementation in the appendix \ldots'' & Comparison with WorldAgents, \cref{sec:app:worldagents} \\
Sec.~4.2 & ``\ldots side by side in randomized positions, with details in the appendix.'' & Details of the user study, \cref{sec:app:protocol} \\
Sec.~4.3 & ``\ldots also with a different image generator (see the appendix).'' & Results with other generators, \cref{sec:app:open} \\
Sec.~4.3 & ``\ldots before and after the 3D optimization (full table in the appendix).'' & Full table, \cref{sec:app:freespace} \\
Sec.~4.3 & ``\ldots with a fixed long step or a fixed short step (full table in the appendix).'' & Full table, \cref{sec:app:step} \\
Sec.~4.4 & ``\ldots with coarse proxy geometry (examples in the appendix).'' & Additional examples, \cref{sec:app:apps} \\
\midrule
\multicolumn{3}{@{}l}{\textit{Further material}} \\
Sec.~3 & Prompts of one expansion step & \cref{sec:app:workflow} \\
Sec.~4.2 & Consistency after a long route and at earlier positions along it & \cref{sec:app:consistency} \\
Sec.~4.2 & Settings of Lyra~2 in the comparison & \cref{sec:app:lyrastart} \\
\bottomrule
\end{tabular}\par
\vspace{1.2em}
}]
\makeatother
\appendix
\makeatletter
\let\appOrigCite\cite
\renewcommand{\cite}[1]{\begingroup\@fileswfalse\appOrigCite{#1}\endgroup}
\makeatother
\noindent We first provide additional comparisons with existing methods (\cref{sec:app:results}) and an additional evaluation on consistency (\cref{sec:app:consistency}). We then report additional ablation studies (\cref{sec:app:ablation}) and give further details of the method and its implementation (\cref{sec:app:method}). Finally, we show additional applications (\cref{sec:app:apps}) and describe the evaluation protocol (\cref{sec:app:protocol}). \Cref{tab:app:guide} lists the sentences of the main paper that refer to the appendix, each with the section that provides the material.

\section{Additional comparisons}
\label{sec:app:results}
\label{sec:app:longroute}
This section provides additional comparisons with existing methods. We first compare \ours with WorldAgents (\cref{sec:app:worldagents}) and WorldMesh (\cref{sec:app:worldmesh}). We then provide additional qualitative comparisons of all methods on long routes (\cref{sec:app:alignedviews}). Finally, we provide the qualitative results of the two-panorama comparison (\cref{sec:app:twopano}).

\subsection{Comparison with WorldAgents}
\label{sec:app:worldagents}
WorldAgents~\cite{app:erkoc2026worldagents} conditions image generation on intermediate 3D reconstructions and verifies each generated view and regenerates it if necessary. Since no official implementation was available at the time of our experiments, we reimplemented WorldAgents following the paper. For a fair comparison, we used GPT Image~2.5, the image generator of \ours, and started both methods from the same input image. Since WorldAgents generates only a fixed number of views around the input, we compare the two methods within $3\bar d_0$ of the start (\cref{tab:app:worldagents}), with the metrics of \cref{tab:longrange} of the main paper. \ours achieves higher CLIP-IQA+ and coverage. WorldAgents obtains a slightly higher Q-Align because Q-Align rewards partly empty frames: its views with large uncovered regions score higher than its fully covered views. In the user study, participants preferred \ours over WorldAgents in 98.2\% of the answers. Qualitative results are shown in \cref{fig:app:own:clock,fig:app:own:ruins,fig:app:own:street}. As the camera moves away from the start, the views of WorldAgents show stripe artifacts and large empty regions, because its world covers only the surroundings of the input, whereas the views of \ours remain complete along the whole path.
\begin{table}[ht]
\centering
\caption{\textbf{Comparison with our reimplementation of WorldAgents} within $3\,\bar d_0$ of the start. $^\dagger$Higher because Q-Align rewards partly empty frames.}
\label{tab:app:worldagents}
\footnotesize
\begin{tabular}{@{}lccc@{}}
\toprule
Method & CLIP-IQA+$\uparrow$ & Q-Align$\uparrow$ & Cover.\ (\%)$\uparrow$ \\
\midrule
WorldAgents (reimpl.) & 0.389 & \best{2.96}$^\dagger$ & 51.8 \\
\textbf{\ours} & \best{0.505} & 2.90 & \best{99.8} \\
\bottomrule
\end{tabular}
\end{table}

\subsection{Comparison with WorldMesh}
\label{sec:app:worldmesh}
\begin{figure*}[t]
\centering
\includegraphics[width=\linewidth]{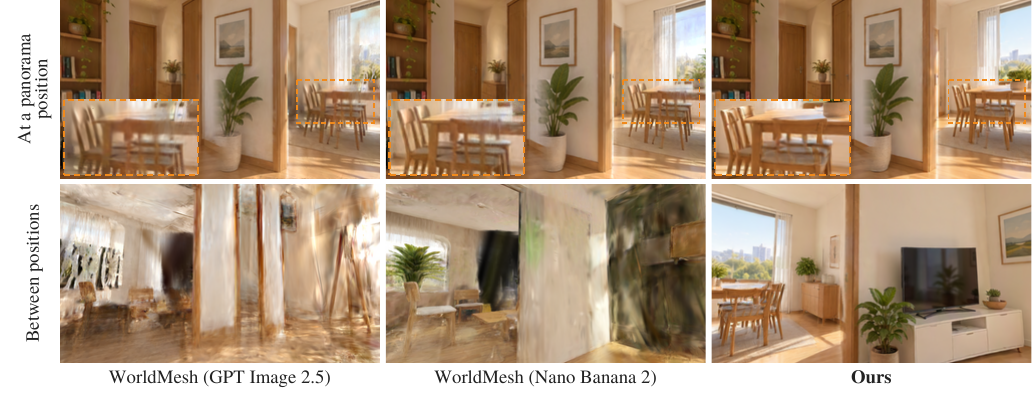}
\caption{\textbf{Comparison with WorldMesh in the living room.} All columns start from the same input, and WorldMesh is run with GPT Image 2.5 and with Nano Banana 2. At a panorama position, the viewpoint is approximately the same for all methods and is one of the training cameras of WorldMesh. Between positions, each method is shown on its own path in the same viewing direction, since WorldMesh places its cameras on a loop around the room, whereas \ours expands along a route toward the dining area. Dashed boxes mark the enlarged regions.}
\label{fig:app:worldmesh}
\end{figure*}

WorldMesh~\cite{app:schneider2026worldmesh} generates a 3DGS scene of multiple rooms from a floor plan. Since it requires a floor plan as additional input, we derived one from the input panorama and provided the panorama and the floor plan to WorldMesh, so that the two methods start from the same input. We ran WorldMesh with FLUX.2~[klein]~9B, an open-weight image generator supported by its official implementation, and evaluated three rooms with the cameras of the two-panorama comparison (\cref{tab:app:worldmesh}), where \ours preserves the input more faithfully and renders sharper views in all three rooms. To verify that this result does not depend on the image generator, we also ran WorldMesh with GPT Image~2.5, which \ours uses, and with Nano Banana~2 in a living room (\cref{fig:app:worldmesh}). With either generator, WorldMesh still degrades on views between its training cameras, whereas \ours remains sharp.
\begin{table}[ht]
\centering
\caption{\textbf{Comparison with WorldMesh from the same input.} Same cameras as \cref{tab:main}. \tintkey{rankA}{\textbf{Best}} per scene.}
\label{tab:app:worldmesh}
\footnotesize
\setlength{\tabcolsep}{3pt}
\resizebox{\linewidth}{!}{\begin{tabular}{@{}llcccc@{}}
\toprule
Scene & Method & PSNR$\uparrow$ & LPIPS$\downarrow$ & CLIP-IQA+$\uparrow$ & Held-out$\uparrow$ \\
\midrule
Illustrated room & WorldMesh & 14.39 & 0.493 & 0.341 & 0.319 \\
 & \textbf{\ours} & \best{38.29} & \best{0.064} & \best{0.569} & \best{0.537} \\
\addlinespace[2pt]
Photographic room & WorldMesh & 15.19 & 0.451 & 0.381 & 0.321 \\
 & \textbf{\ours} & \best{28.35} & \best{0.094} & \best{0.544} & \best{0.550} \\
\addlinespace[2pt]
Japanese room & WorldMesh & 12.29 & 0.512 & 0.355 & 0.319 \\
 & \textbf{\ours} & \best{35.47} & \best{0.068} & \best{0.521} & \best{0.517} \\
\bottomrule
\end{tabular}}
\end{table}

\subsection{Additional qualitative comparisons}
\label{sec:app:alignedviews}
\begin{figure*}[t]
\centering
\includegraphics[width=\linewidth,height=.82\textheight,keepaspectratio]{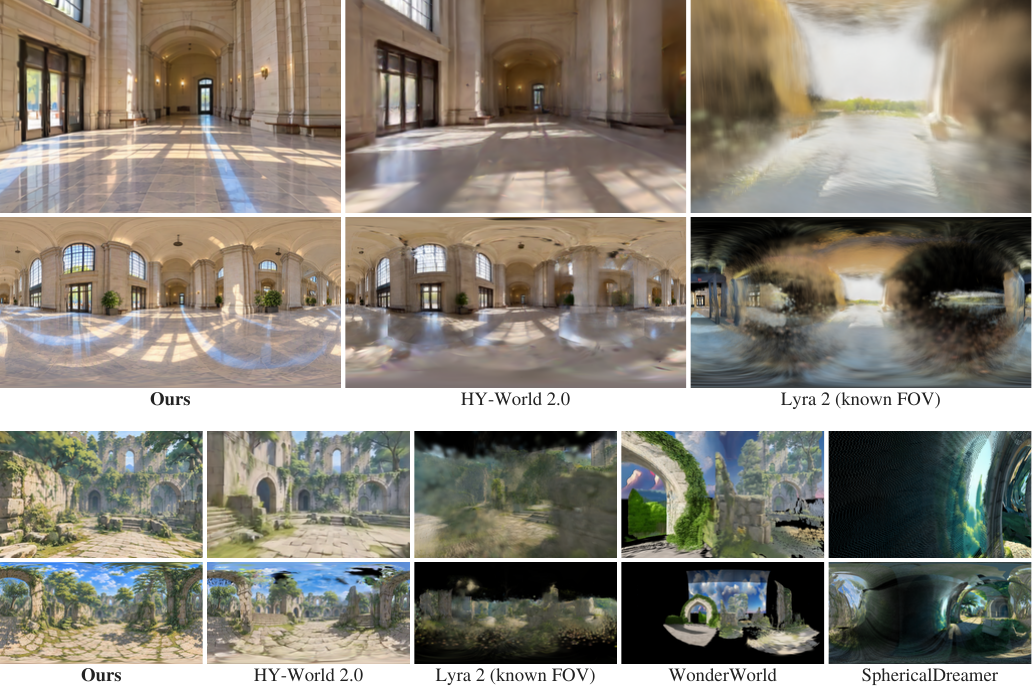}
\caption{\textbf{Comparison at the same positions.} The hall (top) and the ruins (bottom) at the route endpoint, with the same position and heading for all methods. Black regions are areas that a method does not cover.}
\label{fig:routecomparison}
\end{figure*}

In the comparison of Sec.~4.2 of the main paper (\cref{tab:longrange}), each method follows a camera path suited to its own world, since a single shared route would disadvantage the baselines. For completeness, we compare all methods here at the same positions and headings on our routes. \Cref{fig:routecomparison} compares the methods at the route endpoints of two scenes. At the endpoints, \ours covers the full panorama with sharp detail, HY-World~2.0 covers it with blurred detail, and Lyra~2, WonderWorld and SphericalDreamer leave most of it uncovered or distorted. Additional results of the comparison in Sec.~4.2 of the main paper are shown at the end of the appendix (\cref{fig:app:own:clock,fig:app:own:ruins,fig:app:own:street,fig:app:own:flower,fig:app:own:hall}).

\subsection{Qualitative two-panorama comparison}
\label{sec:app:twopano}
\begin{figure*}[t]
\centering
\includegraphics[width=\textwidth]{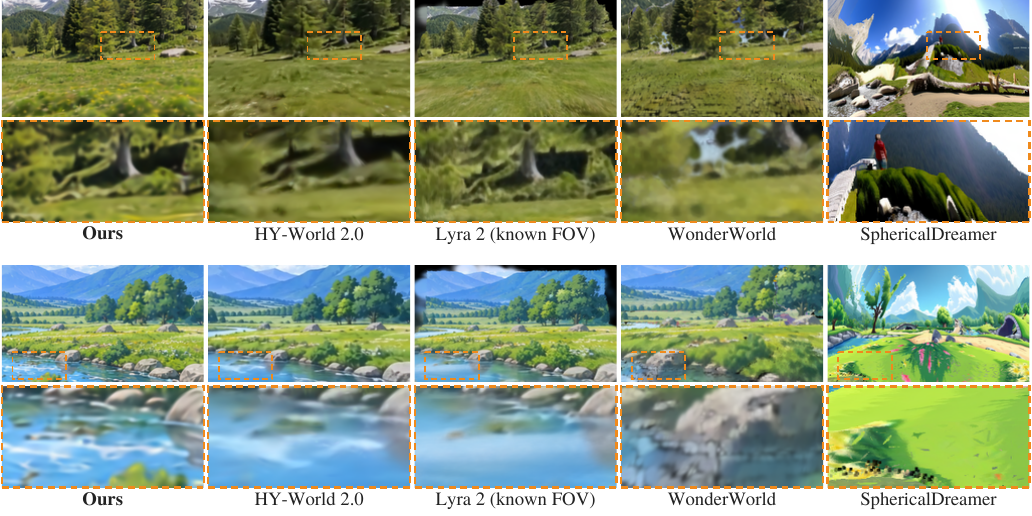}
\caption{\textbf{Two-panorama comparison.} A forest (top) and a meadow with a stream (bottom). Each column shows one method rendered from the same camera, with an enlarged view of the dashed box below.}
\label{fig:qual}
\end{figure*}

The main paper reports the scores of the two-panorama comparison (\cref{tab:main}). We complement these scores with qualitative results in \cref{fig:qual}, where all methods are rendered from the same camera. \ours keeps the ripples on the stream sharp, whereas HY-World~2.0 and Lyra~2 blur them, and HY-World~2.0 also blurs the tree trunk in the forest. WonderWorld leaves holes between the trees, and SphericalDreamer distorts the geometry.

\section{Additional evaluation on consistency}
\label{sec:app:consistency}
The main paper evaluates how well the input is preserved with the start PSNR and start LPIPS of the two-panorama comparison (\cref{tab:main}), and evaluates image quality along long routes (\cref{tab:longrange}). In this section, we additionally evaluate preservation on these long routes. We first evaluate how well the input panorama is preserved at the start position after the complete route (\cref{sec:app:return}). We then evaluate how well the panorama generated at each later position is preserved after the route moves on (\cref{sec:app:retention}).

\subsection{Consistency with the input after a long route}
\label{sec:app:return}
\begin{figure*}[t]
\centering
\includegraphics[width=\linewidth]{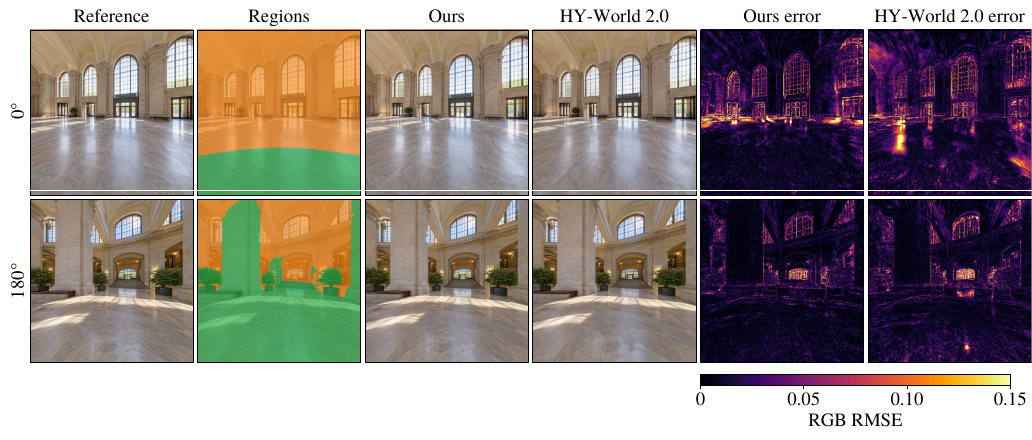}
\caption{\textbf{Errors at the start position after the long hall route.} The rows show views at the start position with headings of 0$^\circ$ and 180$^\circ$ relative to the input view. In the Regions column, green marks the clearly observed regions, orange the remaining regions and dark the excluded regions. The error maps of \ours and HY-World~2.0 share one color scale.}
\label{fig:app:return}
\end{figure*}

A long route adds many more panoramas after the input. To evaluate whether the input is still preserved, we rendered each final world at the start position and compared the renders with the input panorama in the regions that the input shows clearly (\cref{tab:app:return}). \ours preserves these regions better than HY-World~2.0 in most scenes, since later panoramas reuse clearly observed content instead of regenerating it. \Cref{fig:app:return} visualizes the errors for the hall.
\begin{table}[t]
\centering
\caption{\textbf{Preservation of the input after a long route.} PSNR (dB) and LPIPS at the start position in the regions that the input shows clearly, averaged over forward, sideways and backward views. \tintkey{rankA}{\textbf{Best}} and \tintkey{rankB}{\underline{second best}} per scene.}
\label{tab:app:return}
\footnotesize
\setlength{\tabcolsep}{2.5pt}
\begin{tabular}{@{}lcccccc@{}}
\toprule
 & \multicolumn{2}{c}{\textbf{\ours}} & \multicolumn{2}{c}{HY-World 2.0} & \multicolumn{2}{c}{HY + ArtiFixer} \\
\cmidrule(lr){2-3}\cmidrule(lr){4-5}\cmidrule(lr){6-7}
Scene & PSNR$\uparrow$ & LPIPS$\downarrow$ & PSNR$\uparrow$ & LPIPS$\downarrow$ & PSNR$\uparrow$ & LPIPS$\downarrow$ \\
\midrule
Hall & \best{37.11} & \best{0.095} & \second{33.32} & 0.217 & 32.49 & \second{0.213} \\
Flower hills & \second{25.77} & \best{0.156} & \best{26.03} & \second{0.174} & 22.94 & 0.283 \\
Clock tower street & \best{28.47} & \best{0.080} & \second{27.89} & \second{0.111} & 27.28 & 0.119 \\
Ruins & \best{31.56} & \best{0.095} & \second{29.83} & \second{0.169} & 28.91 & 0.193 \\
Japanese street & \best{29.29} & \best{0.135} & \second{28.37} & 0.299 & 27.84 & \second{0.289} \\
\midrule
Average & \best{30.44} & \best{0.112} & \second{29.09} & \second{0.194} & 27.89 & 0.219 \\
\bottomrule
\end{tabular}
\end{table}

\subsection{Consistency at earlier positions along a route}
\label{sec:app:retention}
We also evaluate whether the panoramas added along a route are preserved as the route continues. For each position between the start and the end of a route, we render the world at the end of the route and compare the render with the panorama of that position in the regions that it shows clearly (\cref{tab:app:retention}). Over the 34 positions of the five routes, the world at the end of the route reaches 26.86\,dB PSNR and an LPIPS of 0.155 on average. This indicates that the world remains consistent with the panoramas of the earlier positions as the route continues.
\begin{table}[t]
\centering
\caption{\textbf{Consistency at earlier positions along a long route.} PSNR (dB) and LPIPS of the world at the end of the route against the panorama of each earlier position, in the regions that the panorama shows clearly. Means over the positions between the start and the last position, with forward, sideways and backward views.}
\label{tab:app:retention}
\footnotesize
\setlength{\tabcolsep}{3pt}
\begin{tabular}{@{}lccc@{}}
\toprule
Scene & Positions & PSNR$\uparrow$ & LPIPS$\downarrow$ \\
\midrule
Hall & 4 & 32.88 & 0.055 \\
Flower hills & 11 & 22.57 & 0.250 \\
Clock tower street & 9 & 28.52 & 0.089 \\
Ruins & 5 & 27.76 & 0.136 \\
Japanese street & 5 & 27.60 & 0.165 \\
\midrule
All positions & 34 & 26.86 & 0.155 \\
\bottomrule
\end{tabular}
\end{table}

\section{Additional ablation studies}
\label{sec:app:ablation}
The main paper ablates the step policy, free-space pruning and the image generator. This section provides the full results of these three ablations.
\subsection{Step policy}
\label{sec:app:step}
\begin{table}[t]
\centering
\caption{\textbf{Step length.} Lowest 10\% of CLIP-IQA+ and Q-Align over views sampled along each route, averaged over three scenes (the flower hills, the sunset street and the clock tower street). Fixed $k$ always steps $k\,\dfifty$. (a) Fixed long steps. (b) Fixed short steps, with the average number of panoramas used to cover routes of similar length. \tintkey{rankA}{\textbf{Best}} and \tintkey{rankB}{\underline{second best}} per column.}
\label{tab:steppolicy}
\footnotesize
\setlength{\tabcolsep}{4pt}
\begin{tabular}{@{}lcc@{}}
\toprule
(a) Step & CLIP-IQA+$\uparrow$ & Q-Align$\uparrow$ \\
\midrule
Fixed 2.0 & \second{0.392} & \second{2.196} \\
Fixed 3.0 & 0.331 & 2.025 \\
\textbf{\ours} & \best{0.432} & \best{2.450} \\
\bottomrule
\end{tabular}
\hspace{6pt}
\begin{tabular}{@{}lccc@{}}
\toprule
(b) Step & Panoramas & CLIP-IQA+$\uparrow$ & Q-Align$\uparrow$ \\
\midrule
Fixed 0.5 & 8.3 & \second{0.430} & \second{2.419} \\
\textbf{\ours} & 3.7 & \best{0.432} & \best{2.450} \\
\bottomrule
\end{tabular}
\end{table}

The step policy of \ours starts from $1.5\,\dfifty$ and shortens a step only when a check fails. To evaluate this design, we compared it with fixed step lengths on several routes and report the averages over the scenes (\cref{tab:steppolicy}). Fixed long steps of $2.0\,\dfifty$ and $3.0\,\dfifty$ lower the image quality, and \ours obtains the highest scores (\cref{tab:steppolicy}a). Fixed short steps of $0.5\,\dfifty$ reach the same quality as \ours, but need more than twice as many panoramas (\cref{tab:steppolicy}b). Since fixed steps of $2.0\,\dfifty$ and $3.0\,\dfifty$ already lower the quality (\cref{tab:steppolicy}a), we use $1.5\,\dfifty$ as the longest step.

\begin{figure*}[t]
\centering
\includegraphics[width=\linewidth]{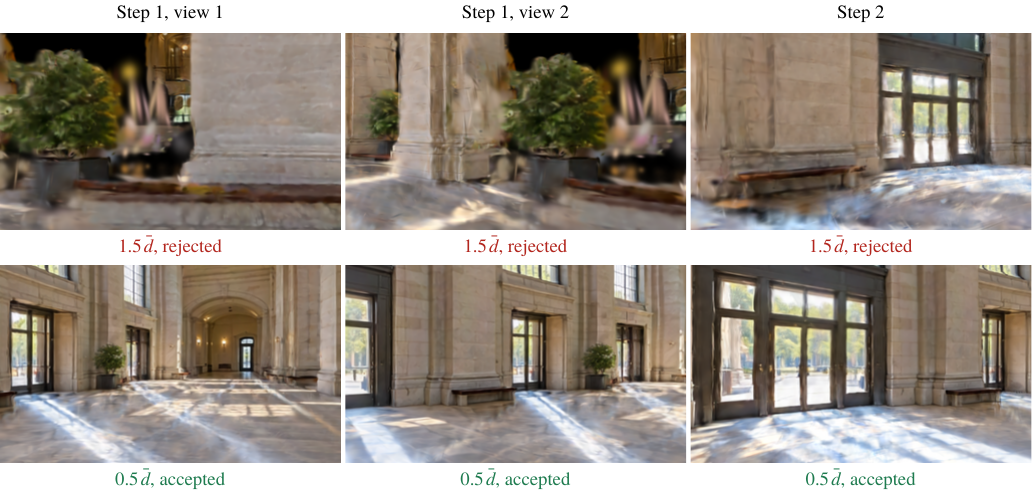}
\caption{\textbf{Step-length check in the hall.} Each image is rendered from the updated 3DGS world at the midpoint between the previous and the new position, without ArtiFixer~\protect\cite{app:delutio2026artifixer}. The step of $1.5\,\dfifty$ (top) leaves holes, blurred plants and floating fragments and is rejected, and the step of $0.5\,\dfifty$ (bottom) passes the check.}
\label{fig:app:stepcheck}
\end{figure*}
\begin{figure*}[t]
\centering
\includegraphics[width=\linewidth]{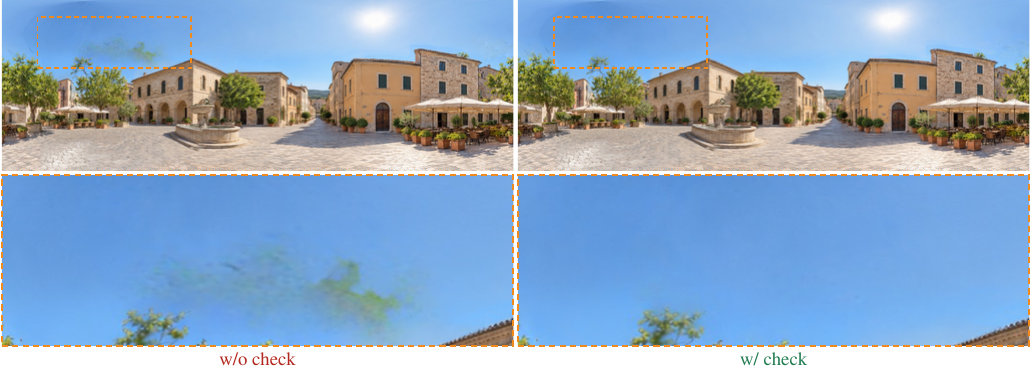}
\caption{\textbf{World-level check in the town square.} Each column shows the render at an earlier position after the step (top) and an enlarged region (bottom, dashed box). Without the check (w/o check), the step of $1.5\,\dfifty$ is kept, green fragments appear in the sky and the far-field PSNR at this position drops from 31.74 to 30.13\,dB. With the check (w/ check), this step is rejected and the step of $1.0\,\dfifty$ is used, and the PSNR drops only to 30.89\,dB.}
\label{fig:app:worldcheck}
\end{figure*}
\Cref{fig:app:stepcheck,fig:app:worldcheck} show the two checks that shorten a step. In the hall, the step of $1.5\,\dfifty$ fails the step-length check, and a shorter step passes (\cref{fig:app:stepcheck}). In the town square, the step of $1.5\,\dfifty$ would degrade the far field at an earlier position, and the world-level check therefore rejects it, so that a shorter step is used (\cref{fig:app:worldcheck}).
\subsection{Free-space pruning}
\label{sec:app:freespace}
\begin{figure*}[t]
\centering
\includegraphics[width=\linewidth]{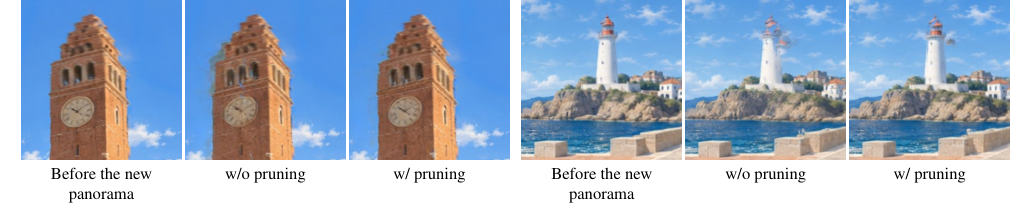}
\caption{\textbf{Free-space pruning.} Two scenes, the clock market (left) and the lighthouse (right), viewed from an earlier position before the new panorama is added and after the 3D optimization with it. Without pruning, new Gaussians appear in front of the clock tower and beside the lighthouse. With pruning, these regions stay clear.}
\label{fig:app:fsexamples}
\end{figure*}

Free-space pruning removes new Gaussians that lie in front of surfaces observed from earlier positions. To evaluate its effect, we measured the far-field PSNR at each earlier position before and after the 3D optimization with a new panorama (\cref{tab:freespace}). Without pruning, the far field drops by up to 1.66\,dB, whereas pruning limits the drop to at most 0.88\,dB. \Cref{fig:app:fsexamples} shows this effect in views from an earlier position.
We use the same ratio threshold $\rho=0.9$ (\cref{sec:method:world}) in all scenes. A new Gaussian is removed only when it lies at less than $0.9$ times the depth of the earlier observed surface, so that Gaussians on or near that surface are kept.
\providecommand{\appdashsep}{\hskip 4pt\raisebox{-\dp\strutbox}{\vbox to \dimexpr\ht\strutbox+\dp\strutbox\relax{\leaders\vbox to 3pt{\hrule height 1.8pt width 0.4pt\vss}\vfill}}\hskip 4pt}
\begin{table}[t]
\centering
\caption{\textbf{Free-space pruning.} Far-field PSNR (dB) at each earlier position before the 3D optimization with a new panorama (Before) and after it, w/o and w/ pruning. \textit{Italics}: a drop of more than 1\,dB. \tintkey{rankA}{\textbf{Best}} of the two variants per row.}
\label{tab:freespace}
\footnotesize
\setlength{\tabcolsep}{3pt}
\begin{tabular}{@{}llc!{\appdashsep}cc@{}}
\toprule
Scene & Position & Before & w/o pruning & w/ pruning \\
\midrule
Stone crossroads & A & 25.61 & 24.88 & \best{25.16} \\
 & B & 25.03 & \textit{24.02} & \best{24.68} \\
\addlinespace[2pt]
Lighthouse & A & 30.99 & \textit{29.72} & \best{30.11} \\
 & B & 30.11 & 29.23 & \best{30.03} \\
\addlinespace[2pt]
Hill tower & A & 30.14 & \textit{28.48} & \best{29.70} \\
\addlinespace[2pt]
Clock market & A & 30.00 & 29.24 & \best{29.34} \\
 & B & 30.88 & \textit{29.70} & \best{30.28} \\
\bottomrule
\end{tabular}

\end{table}

\subsection{Ablation with other image generators}
\label{sec:app:open}
\label{sec:app:flux}
\begin{figure*}[t]
\centering
\includegraphics[width=\linewidth]{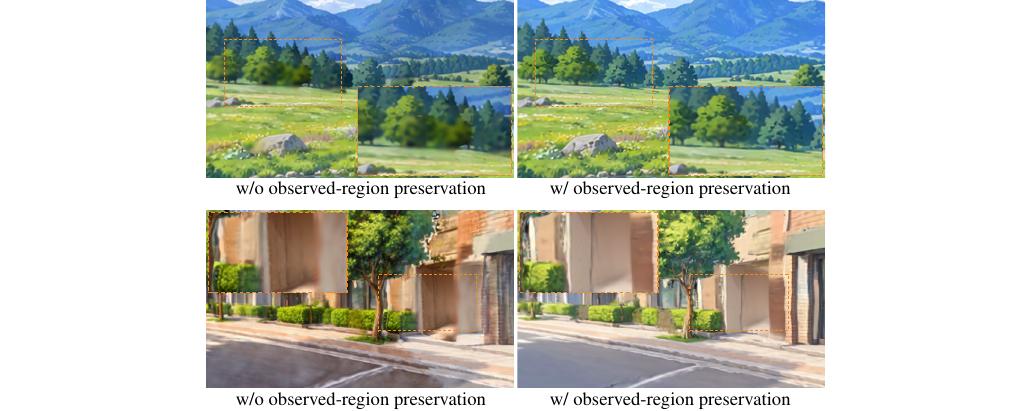}
\caption{\textbf{Observed-region preservation with FLUX.2-dev.} Renders of the 3DGS world built from the input panorama and one new panorama, at the same pose, w/o and w/ observed-region preservation, for two scenes. Without the preservation, the trees (top) and the hedge (bottom) observed in the input are regenerated and appear blurred in the world, and with it they are preserved. Dashed boxes mark the enlarged region.}
\label{fig:app:crossgen}
\end{figure*}

\begin{table*}[t]
\centering
\caption{\textbf{Effect of the first two stages with three image generators.} Means over the eight scenes of \cref{tab:ablation}, with the same metrics. \tintkey{rankA}{\textbf{Best}} and \tintkey{rankB}{\underline{second best}} per column.}
\label{tab:app:genladder}
\footnotesize
\setlength{\tabcolsep}{3pt}
\begin{tabular}{@{}lccccccccc@{}}
\toprule
 & \multicolumn{3}{c}{GPT Image~2.5} & \multicolumn{3}{c}{FLUX.2-dev} & \multicolumn{3}{c}{Nano Banana~2} \\
\cmidrule(lr){2-4}\cmidrule(lr){5-7}\cmidrule(l){8-10}
Stage added & PSNR$\uparrow$ & mid$\uparrow$ & tail10$\uparrow$ & PSNR$\uparrow$ & mid$\uparrow$ & tail10$\uparrow$ & PSNR$\uparrow$ & mid$\uparrow$ & tail10$\uparrow$ \\
\midrule
Base generator & 27.37 & 0.363 & 0.272 & 26.50 & 0.344 & 0.262 & 27.33 & 0.376 & 0.283 \\
+ Condition image & \second{31.87} & \second{0.471} & \second{0.391} & \second{29.61} & \second{0.460} & \second{0.371} & \second{32.19} & \second{0.460} & \second{0.380} \\
+ Obs.-region pres. & \best{33.27} & \best{0.484} & \best{0.398} & \best{33.84} & \best{0.477} & \best{0.377} & \best{33.55} & \best{0.474} & \best{0.384} \\
\bottomrule
\end{tabular}
\end{table*}
In the main paper, we report that the gain of the first two stages also holds with a different image generator. Here, we provide the full results. We repeated the ablation with the open-weight FLUX.2-dev and with Nano Banana~2 on the scenes of \cref{tab:ablation} (\cref{tab:app:genladder}). With all three generators, each stage raises the input-panorama PSNR and CLIP-IQA+. With FLUX.2-dev, observed-region preservation raises the input-panorama PSNR by 4.23\,dB on average. \Cref{fig:app:crossgen} shows two examples, where the trees and the hedge observed in the input remain sharp with observed-region preservation.
\nocite{wu2025qwenimage}

\section{Method and implementation details}
\label{sec:app:method}
This section gives additional details on the object-level check (\cref{sec:app:gen}), the greedy step policy (\cref{sec:app:stepalg}), the models (\cref{sec:app:impl}), and the prompts of one expansion step (\cref{sec:app:workflow}).

\subsection{Object-level check}
\label{sec:app:gen}
In the first object-level check (\cref{sec:method:vlm}), the VLM decides whether to keep or regenerate an object as a whole when the boundary between kept and redrawn pixels crosses it. We send an object to this check when the new position sees it at a grazing angle, when the boundary crosses it, or when an earlier panorama shows it completely at a similar resolution although its pixels would be redrawn. The VLM compares the render of the object in the condition image with its crop from the earlier panorama, and then keeps the object, regenerates it, or leaves the kept pixels unchanged (\cref{fig:app:prompts}).

\paragraph{Blur and crop pairs.}
Where the earlier panorama is magnified at the new position, we blur its projection, so that the generator adds detail instead of enlarging pixels. We compute the magnification $m$ from distance ratios alone and blur with a per-pixel Gaussian width
\begin{equation}
  \sigma(x) = \min\!\bigl(\sigma_{\max},\; \kappa\,(m(x)-1)\,s(m(x))\bigr),
  \label{eq:sigma}
\end{equation}
where $s$ rises smoothly from 0 at $m_{\mathrm{lo}}=1.2$ to 1 at $m_{\mathrm{hi}}$, and we set $\sigma_{\max}=16$\,px and $\kappa=4$\,px. We compute the blur with normalized convolution~\cite{app:knutsson1993normalized}, so that missing pixels do not darken the average. The paired crops, which show the generator the original materials of the magnified regions, are selected from regions~\cite{app:felzenszwalb2004efficient} ranked by area times mean $\max(0,m-m_{\mathrm{lo}})$.

\subsection{Greedy step policy}
\label{sec:app:stepalg}
\ours tries the step lengths $\lambda_1\dfifty$, $\lambda_2\dfifty$ and $\lambda_3\dfifty$ in this order (\cref{sec:method:expand}), where $\dfifty$ is the median non-sky depth at the current position. \Cref{alg:expand} gives the full algorithm. At each length, \ours generates four panorama candidates, selects one, and allows up to $R=2$ repair rounds before it shortens the step. Every candidate and every repair passes the same checks.

\begin{figure*}[t]
\centering
\includegraphics[width=0.85\linewidth]{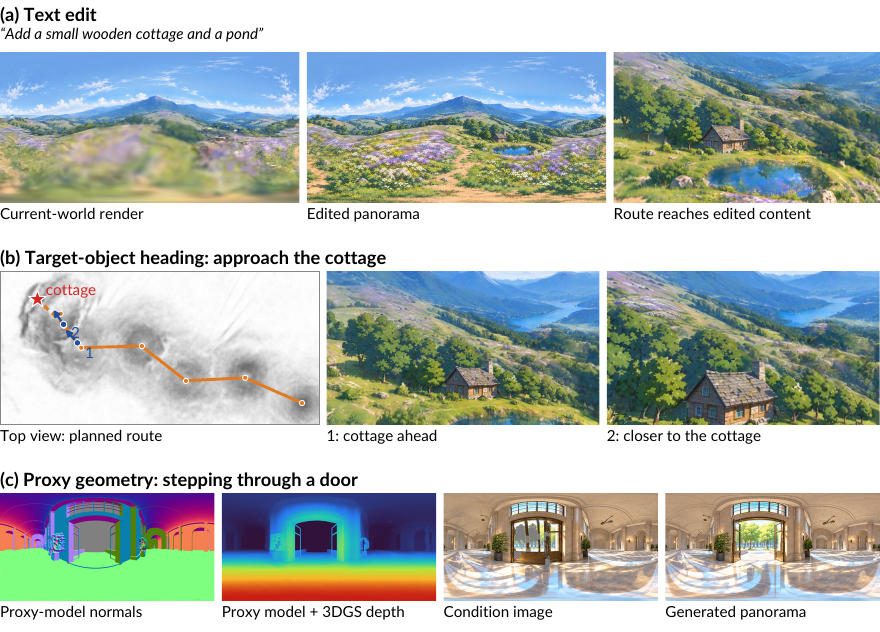}
\caption{\textbf{Controlling expansion with text, target objects and proxy geometry.} (a) A text instruction edits a newly reached panorama, and the edit remains in a later 3DGS route view (with ArtiFixer). (b) A route toward a target selected by the user near the cottage: top view of the route and two views along it. (c) A proxy model guides a step through a door. We show its normals, the depth from the proxy and the 3DGS world, the condition image before the edit that opens the door, and the generated panorama. The condition image combines the geometry of the 3DGS world and the proxy.}
\label{fig:apps}
\end{figure*}

\subsection{Models}
\label{sec:app:impl}
We use GPT Image~2.5 (\texttt{gpt-image-2.5}, high quality) as the image generator and \texttt{gpt-5.6-luna-2026-07-09} as the VLM. We estimate the depth and normals of the input with PaGeR~\cite{app:bozic2026pager}, segment instances with SAM~3~\cite{app:carion2025sam3} and estimate the depth of generated panoramas with WorldMirror~\cite{app:liu2026worldmirror}.

\subsection{Prompts of one expansion step}
\label{sec:app:workflow}
\begin{figure*}[p]
\includegraphics[width=\linewidth]{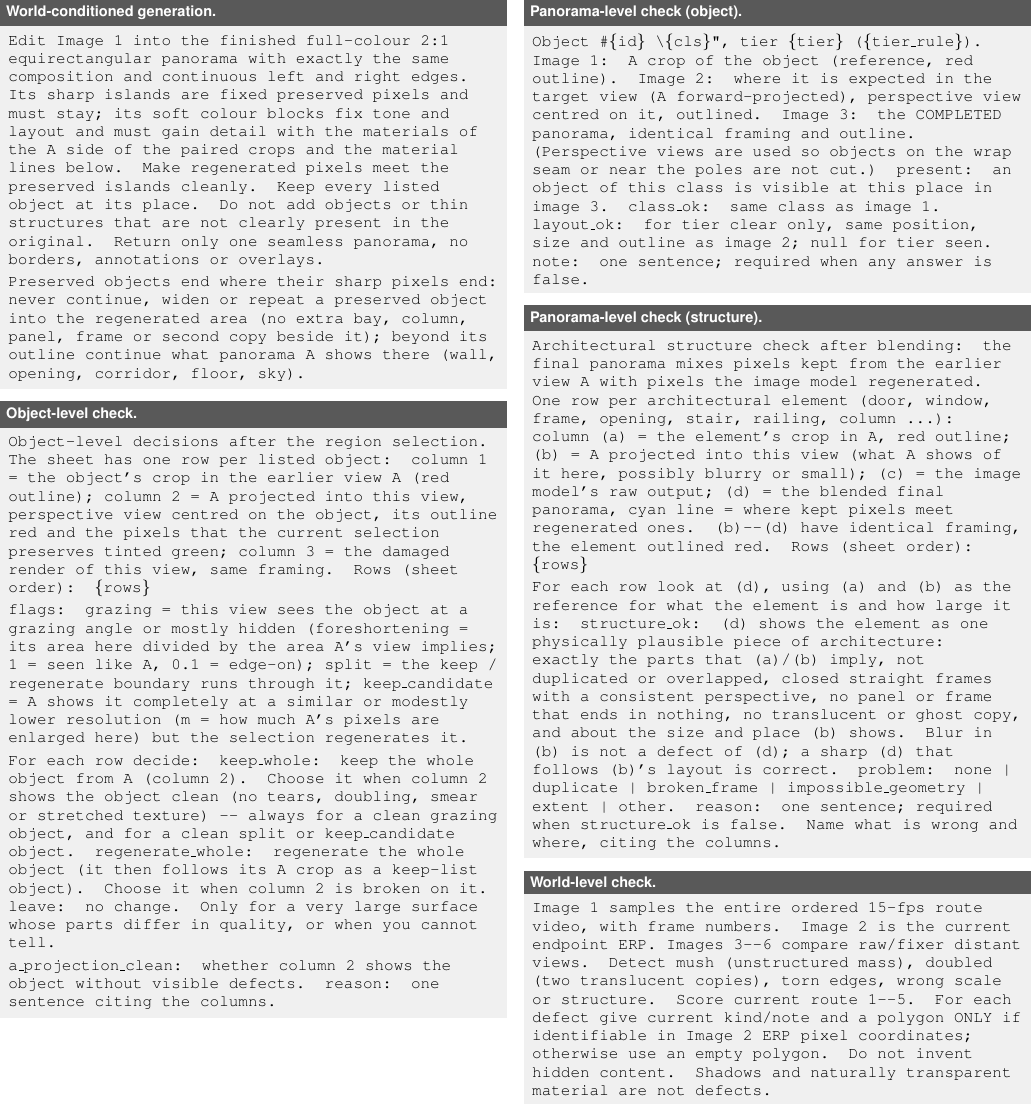}
\caption{\textbf{Prompts.} Texts sent to the image generator and the VLM in one expansion step, with run-time fields in braces. ERP denotes the equirectangular panorama. The keep list contains the objects of the earlier panorama that the new panorama keeps. An object of tier \emph{clear} keeps its position, size and outline, and an object of tier \emph{seen}, which was observed from farther away, keeps its class and place.}
\label{fig:app:prompts}
\end{figure*}

\Cref{fig:app:prompts} gives the prompts sent to the image generator and to the VLM in one expansion step. In the prompts, A is the panorama at the earlier position and B the new position, and fields in braces are filled at run time.

\section{Additional applications}
\label{sec:app:apps}
This section shows examples of the user control of \cref{sec:exp:apps} of the main paper (\cref{fig:apps}) and our interactive application (\cref{fig:app:app}).
\begin{algorithm}[t]
\caption{\textbf{Greedy step policy.} Keep the largest step that passes the checks after repair.}
\label{alg:expand}
\small
\begin{algorithmic}[1]
\Require 3DGS world $\mathcal{G}$ at position $\mathbf{c}$, heading $\mathbf{d}$, scale \dfifty at the current position
\For{$s\in\mathcal{S}$, in descending order}
  \State generate $I$ at $\mathbf{c}+s\mathbf{d}$
  \State panorama-level check and repair (\cref{sec:method:vlm})
  \State $\mathcal{G}'\gets$ joint optimization of $\mathcal{G}$ and $I$
  \State $v\gets V(\mathcal{G}')$ \Comment{far field, route video}
  \For{$r=1,\dots,R$ while $v\ne\mathrm{pass}$}
    \State repair $I$ and repeat the panorama-level check
    \State re-optimize $\mathcal{G}'$ and set $v\gets V(\mathcal{G}')$
  \EndFor
  \If{$v=\mathrm{pass}$}
    \State keep $(I,\mathcal{G}')$ and \Return \Comment{select next position}
  \EndIf
  \State discard $I$ \Comment{retry from $\mathcal{G}$ at smaller $s$}
\EndFor
\State stop
\end{algorithmic}
\end{algorithm}

\paragraph{User control.}
The user can edit the panorama of a step with a text instruction, and \ours propagates the edit to the 3DGS world (\cref{fig:apps}a). The user can select a target, and \ours expands the world toward it step by step (\cref{fig:apps}b). The user can also control the global layout with a coarse proxy model of the scene, whose depth and normals guide the generation (the condition image combines the geometry of the 3DGS world and the proxy, \cref{fig:apps}c).
\paragraph{Interactive application.}
We build an interactive application in which the user navigates the 3DGS world and selects the target of world expansion (\cref{fig:app:app}a). After each step, the user can verify the judgement of the VLM and annotate further inconsistent regions (\cref{fig:app:app}b).
\section{Evaluation protocol}
\label{sec:app:protocol}
In the main paper, we compare the methods in a two-panorama setting and on long routes. This section gives the sampling of the views, the definitions of the scores, the details of the user study, and the settings of Lyra~2 in the comparison (\cref{sec:app:lyra}).

\paragraph{Views and scores.}
Along a route, we render $832\times480$ pinhole views with a $65^\circ$ horizontal field of view at regular intervals and at 0, 25, 50, 75 and 100\% of the route, facing forward and at 12 headings. We define Tail10 as the mean of the lowest $\lceil0.1n\rceil$ CLIP-IQA+ scores among $n$ views and a pixel as uncovered when its opacity is below 0.5.

\paragraph{Two-panorama setting.}
In the two-panorama setting, all methods start from the same input, follow the same route and are rendered from the same cameras: 13 positions per segment at four headings, eight sideways held-out cameras and the input camera.

\paragraph{Details of the user study.}
In the user study (\cref{tab:userstudy}), each opponent appears in eight questions, four route videos rated on all four aspects and four screenshots rated on sharpness and style fidelity (216 answers each for sharpness and fidelity, 108 for stability and completeness, 648 overall). The order of the question blocks and of the questions within a block is randomized per participant, and the side on which \ours{} appears is balanced across questions. The participants took part voluntarily, and we recorded their answers anonymously.

\subsection{Settings of Lyra 2 in the comparison}
\label{sec:app:lyra}
Lyra~2 generates a video along a camera path and reconstructs a 3DGS world from its frames. To compare with Lyra~2 in its most favorable configuration, we examine two settings of its reconstruction stage and its input view after a long route.
\paragraph{Field of view.}
By default, Lyra~2 reconstructs its generated videos with intrinsics estimated by ViPE~\cite{app:huang2025vipe}, which underestimates the 60$^\circ$ field of view used for generation. For a fair comparison, we provide the known field of view to the reconstruction, and the two-panorama comparison (\cref{tab:main}) reports this setting. It improves the image quality and the coverage of Lyra~2.

\begin{figure*}[p]
\centering
\includegraphics[width=0.88\linewidth,height=.82\textheight,keepaspectratio]{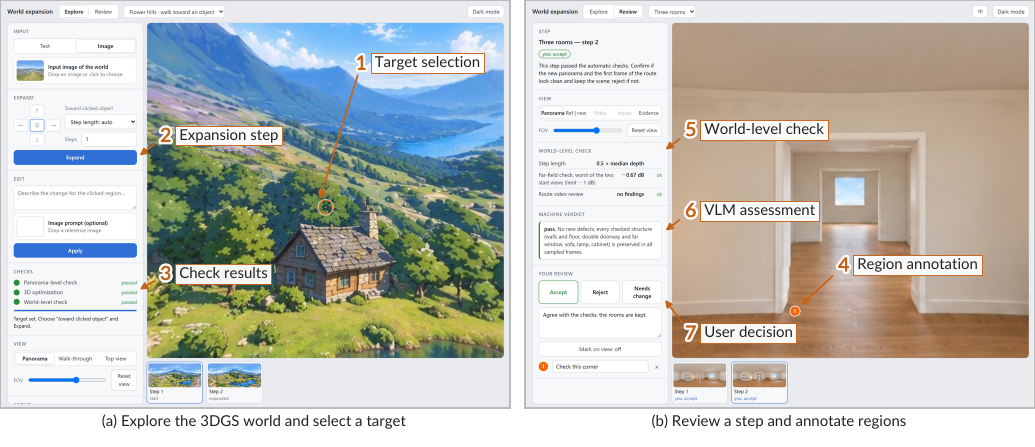}
\caption{\textbf{Interactive application.} (a) Exploration view: the user can navigate the 3DGS world and select the target of world expansion. (b) Review view of one step: the new panorama, the result of the world-level check and the VLM verdict. The user can verify the judgement of the VLM and annotate further inconsistent regions.}
\label{fig:app:app}
\par\vspace{8pt}
\includegraphics[width=0.88\linewidth]{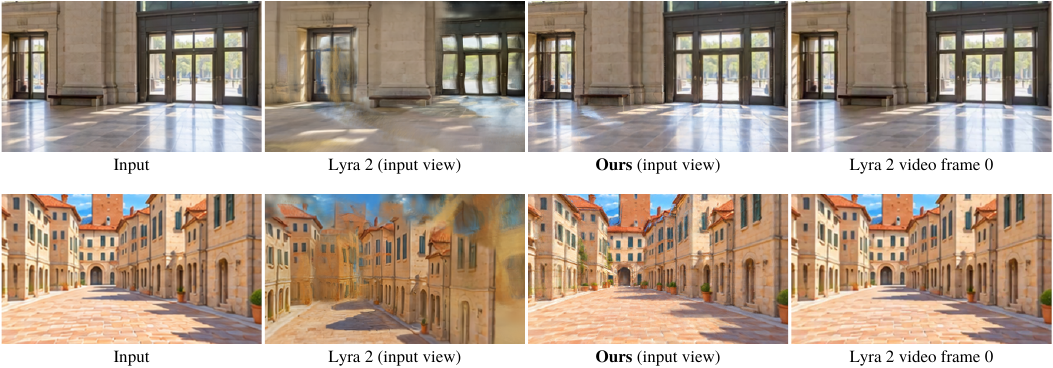}
\caption{\textbf{Input view after a long route.} The first frame of the Lyra~2 video matches the input, and the 3DGS world that Lyra~2 reconstructs from the full video is blurred at the same view.}
\label{fig:app:lyrastart}
\par\vspace{8pt}
\includegraphics[width=0.88\linewidth]{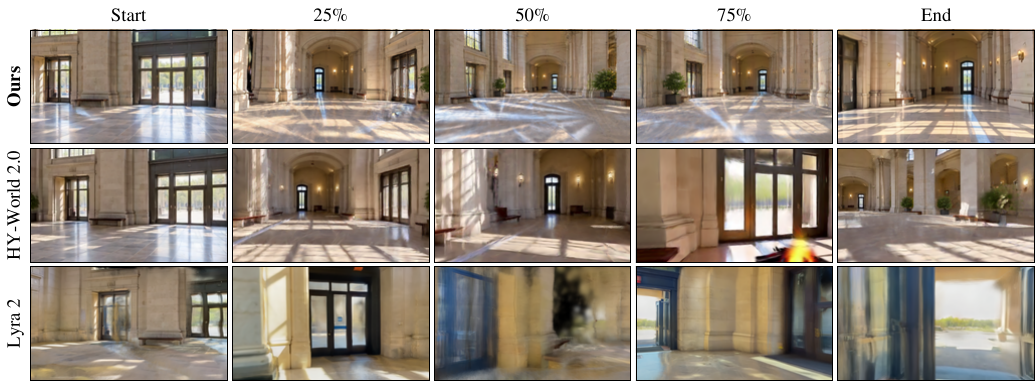}
\caption{\textbf{Additional comparison: hall.} Each method follows a camera path suited to its own world. The columns are equal traveled distances, up to the length of our route.}
\label{fig:app:own:hall}
\end{figure*}

\paragraph{Reconstruction of long videos.}
In its default setting, Lyra~2 reconstructs the world from 128 frames sampled from the video, whereas a long route produces a video with many more frames. To test whether Lyra~2 benefits from more frames, we also reconstruct each long-route video segment by segment, and in a single pass with 256 frames. Neither setting improves the result noticeably. Along the camera path of Lyra~2 itself, the PSNR between its world and its generated frames is 17.72\,dB with the default setting, 17.83\,dB with the segment-wise reconstruction and 17.46\,dB with 256 frames. Under the protocol of \cref{tab:longrange}, the CLIP-IQA+ of Lyra~2 in the near range is between 0.33 and 0.34 with all three settings, against 0.49 for \ours. We therefore report the default setting in the main paper.
\paragraph{Input view after a long route.}
\label{sec:app:lyrastart}
We observed that the worlds of Lyra~2 are blurred at the input view after a long route (\cref{fig:app:lyrastart}). Rendered at the input view of Lyra~2 itself, its worlds reach 13.75\,dB PSNR over the five long routes, although the first frame of its generated video matches the input (34.9--37.1\,dB). We therefore attribute the low scores of Lyra~2 at the start view to the reconstruction from the long video.

\begin{figure*}[p]
\centering
\includegraphics[width=0.9\linewidth]{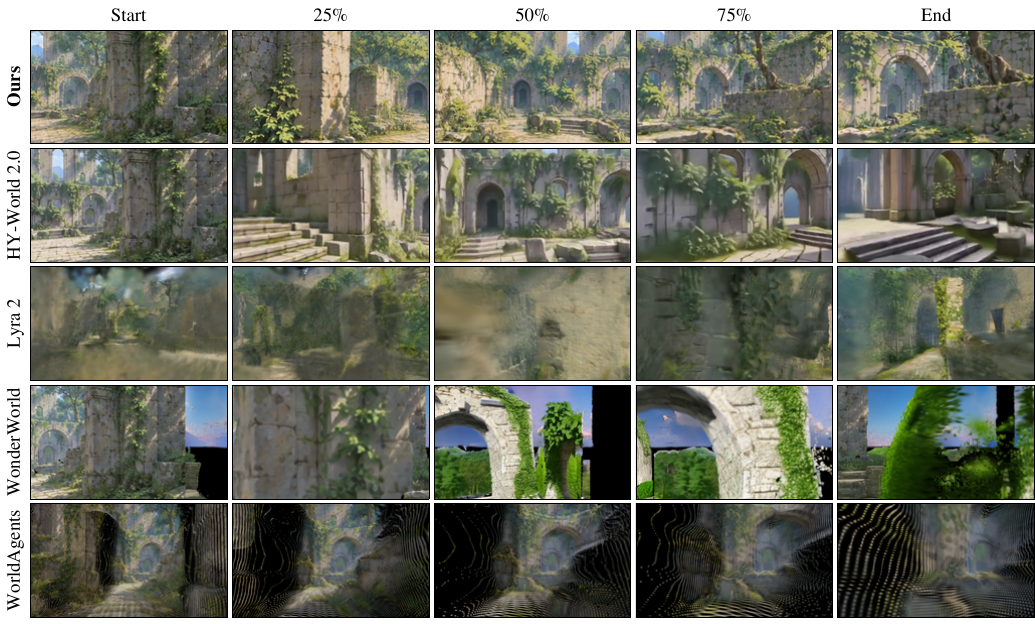}
\caption{\textbf{Additional comparison: ruins.} Each row shows one method at the start, at 25\%, 50\% and 75\%, and at the end of its camera path.}
\label{fig:app:own:ruins}
\par\vspace{8pt}
\includegraphics[width=0.9\linewidth]{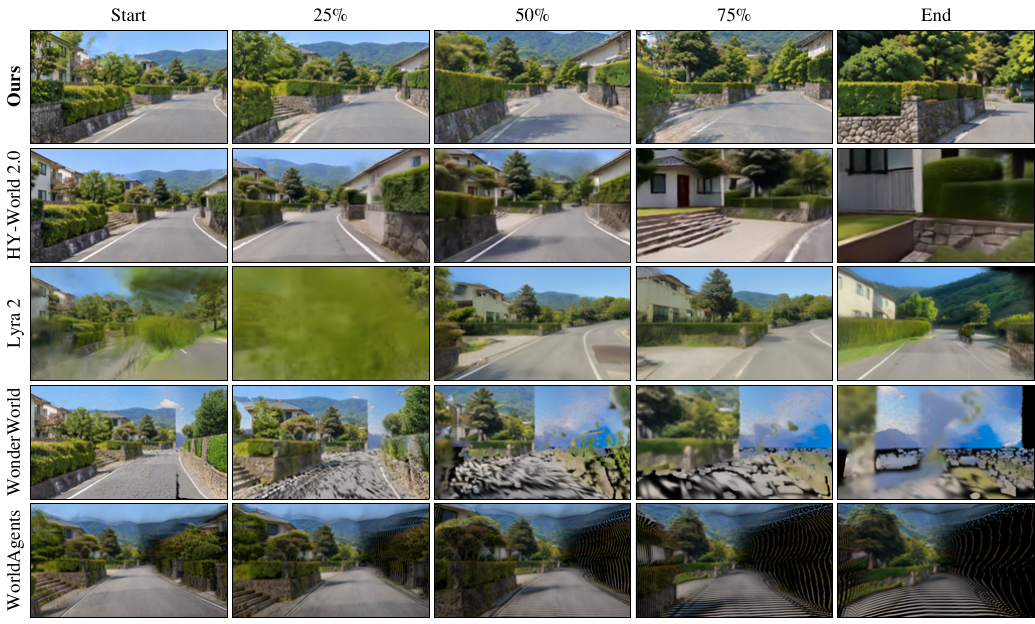}
\caption{\textbf{Additional comparison: Japanese street.} Each row shows one method at the start, at 25\%, 50\% and 75\%, and at the end of its camera path.}
\label{fig:app:own:street}
\end{figure*}

\begin{figure*}[p]
\centering
\includegraphics[width=\linewidth]{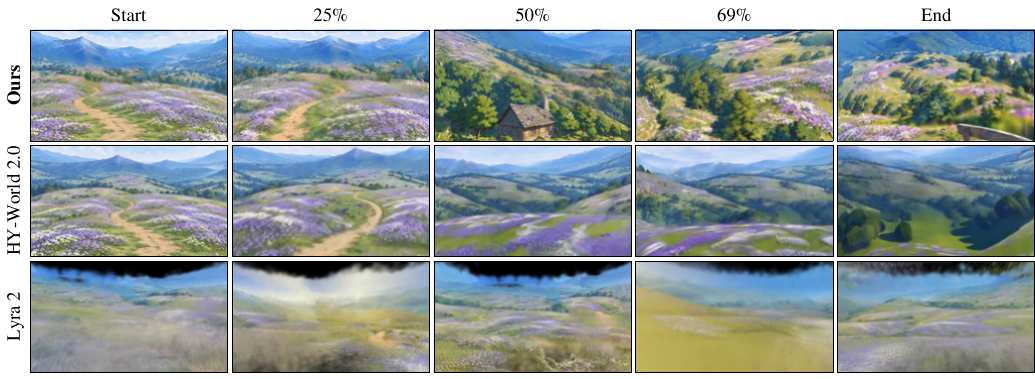}
\caption{\textbf{Additional comparison: flower hills.}}
\label{fig:app:own:flower}
\par\vspace{8pt}
\includegraphics[width=\linewidth]{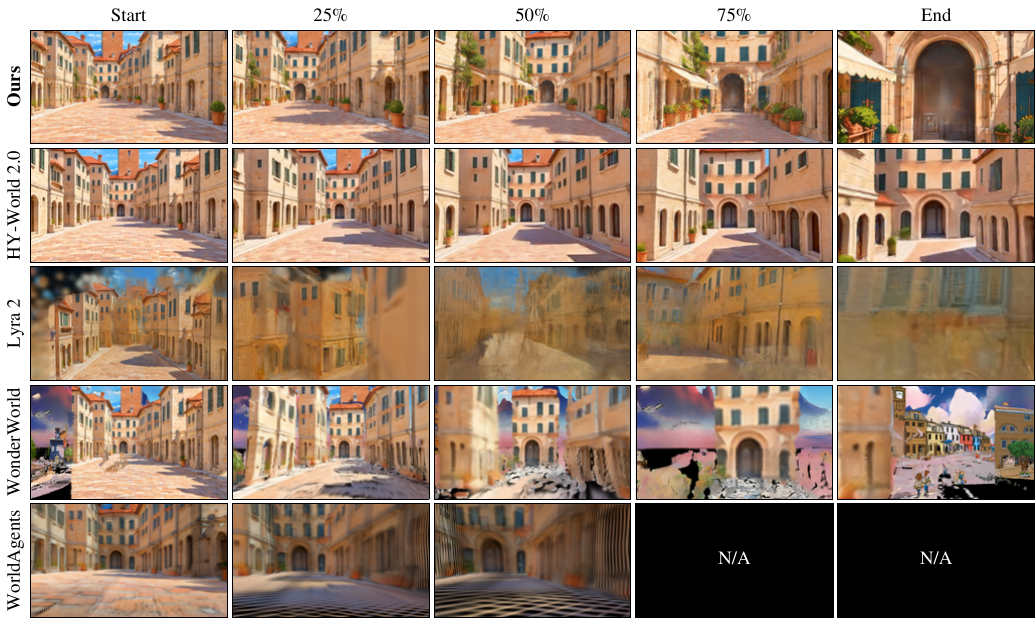}
\caption{\textbf{Additional comparison: clock tower street.} The columns are equal traveled distances, up to the length of our route. The camera path of WorldAgents ends before ours, and the remaining positions are marked N/A.}
\label{fig:app:own:clock}
\end{figure*}

\end{document}